\documentclass[a4paper,fleqn]{cas-dc}

\usepackage[numbers]{natbib}
\usepackage{afterpage}
\usepackage{amsmath}
\usepackage{graphicx}
\usepackage{amsfonts}
\usepackage{amssymb}
\usepackage{booktabs}
\usepackage{colortbl}
\usepackage{paralist}
\usepackage{multirow}
\usepackage{threeparttable}
\usepackage{soul}
\usepackage{multicol} 
\usepackage{float}
\usepackage{caption}
\usepackage{bbm}
\usepackage{comment}
\usepackage{subcaption}
\usepackage{perpage} 
\usepackage{xcolor}   
\usepackage[dvipsnames]{xcolor}
\usepackage[normalem]{ulem}    
\usepackage{commath}
\usepackage{tablefootnote} 
\usepackage{pifont}
\newcommand{\cmark}{\ding{51}}%
\newcommand{\xmark}{\ding{55}}%
\usepackage{textcomp}
\usepackage{hyperref}
\usepackage{tikz}
\usepackage[table]{xcolor}
\definecolor{myblue}{RGB}{70, 160, 200}  

\newcommand{\circlelabel}[1]{%
  \tikz[baseline={([yshift=-1pt]char.base)}]\node[circle,draw,inner sep=1pt,font=\footnotesize](char){#1};%
}


\def\tsc#1{\csdef{#1}{\textsc{\lowercase{#1}}\xspace}}
\tsc{WGM}
\tsc{QE}

\MakePerPage{footnote} 
\begin{document}
\let\WriteBookmarks\relax
\def\floatpagepagefraction{1}
\def\textpagefraction{.001}

\shorttitle{LesionTrace}    

\shortauthors{Oghbaie et al.}  

\title [mode = title]{\textbf{LesionTrace}: A Weakly-Supervised Lesion-Grounded Change Detection for Disease Activity Monitoring in Longitudinal Retinal Imaging}

\author[1,2]{Marzieh Oghbaie}[type=editor,
                        orcid=0000-0001-7391-1612]
\cormark[1]
\ead{marzieh.oghbaie@meduniwien.ac.at}

\author[1,2]{Jos\'e Morano}[orcid=0000-0003-3785-8185]
\author[1,2]{Taha Emre}[orcid=0000-0002-6753-5048]
\author[1,2]{Botond Fazekas}[orcid=0000-0001-6158-2612]
\author[3]{G\"unther Weigert}
\author[3]{Wolf B\"uhl} 
\author[3]{Stefan Sacu} 
\author[1,2]{Hrvoje Bogunovi\'c}[orcid=0000-0002-9168-0894]
\affiliation[1]{organization={Christian Doppler Laboratory for Artificial Intelligence in Retina},
    addressline={Institute of Artificial Intelligence, Center for Medical Data Science, Medical University of Vienna}, 
    country={Austria}}
\affiliation[2]{organization={Comprehensive Center for Artificial Intelligence in Medicine},
    addressline={Medical University of Vienna}, 
    country={Austria}}
\affiliation[3]{organization={Department of Ophthalmology and Optometry},
    addressline={Medical University of Vienna}, 
    country={Austria}}    

\cortext[cor1]{Corresponding author}

\begin{abstract}
Longitudinal retinal monitoring requires identifying where pathological changes occur and how they evolve across visits. Existing approaches either rely on costly pixel-level lesion annotations or formulate change detection as a pair-level classification task. The latter uses only coarse labels as supervision, while the underlying progression is driven by fine-grained spatial lesion changes, creating a supervision gap. Moreover, post-hoc explanations of such models provide limited insight into which lesions persist, resolve, or newly appear between visits.
We propose LesionTrace, a weakly supervised framework for lesion-guided change detection in longitudinal retinal optical coherence tomography~(OCT). LesionTrace predicts the direction of disease activity change while providing clinically meaningful maps that visualize lesion evolution. By combining pseudo-lesion supervision with a directional learning objective, LesionTrace encourages the model to focus on disease-related structural changes rather than clinically irrelevant image differences. These components enable LesionTrace to localize lesion regions at each visit and decompose lesion evolution into content changes within persistent lesions and extent changes corresponding to newly appearing or resolving lesions.
LesionTrace is trained on longitudinal neovascular age-related macular degeneration~(nAMD) data using pair-level change labels. For spatial evaluation, LesionTrace is assessed on per-visit lesion localization and pair-level lesion-change localization, demonstrating generalization to an unseen nAMD patient population and an unseen retinal disease. Compared with post-hoc explanations, LesionTrace improved change-localization AUPRC by \(12.4\) percentage points and visit-level lesion-localisation AUPRC by \(37.3\) percentage points.
Code and checkpoints are available at \hyperlink{https://github.com/marziehoghbaie/LesionTrace}{LesionTrace}.

\end{abstract}

\maketitle
\section{Introduction}
Retinal optical coherence tomography~(OCT) provides high-resolution volumetric scans composed of multiple cross-sectional images, known as B-scans. These images depict the layered structure of the retina and enable visualization of disease-related structural abnormalities.
Longitudinal retinal OCT scans are commonly acquired for screening and patient monitoring. This is particularly important in age-related macular degeneration~(AMD), especially neovascular AMD~(nAMD), where repeated OCT examinations are used to monitor pathological changes during anti-vascular endothelial growth factor~(anti-VEGF) therapy. OCT has become the primary imaging modality in this setting~\cite{schmidt2017view}, as key biomarkers, including intraretinal fluid~(IRF) and subretinal fluid~(SRF), are clearly visible on OCT B-scans~\cite{elsharkawy2021role}. In treatment strategies such as treat-and-extend~(T\&E) protocol~\cite{freund2015treat,silva2018treat}, accurate assessment of these biomarkers is particularly important, as treatment decisions depend on determining whether pathological activity has reduced, remained stable, or worsened between visits.
Moreover, timely treatment following conversion to active nAMD or disease recurrence is important for controlling disease progression and achieving better clinical outcomes~\cite{teo2020detrimental}. Reliable comparison of longitudinal OCT scans is therefore essential for assessing treatment response and guiding follow-up decisions.

However, this comparison remains challenging because OCT volumes are high-resolution and contain multiple B-scans per visit. Assessing lesion evolution across consecutive volumes often requires clinicians to compare corresponding B-scans carefully, making the process time-consuming and subject to inter-observer variability. These challenges motivate automatic change detection methods that can support longitudinal assessment by identifying disease activity changes across visits.

Current automatic change detection approaches can be broadly grouped into two categories based on their supervision signal: those trained with pair-level change labels and those trained with pixel-level annotations.
In the first category, change detection is formulated as pair-level classification, using labels such as \textit{improved}, \textit{stable}, or \textit{worsened}, describing the overall direction of change between visits~\cite{zeghlache2025deep, kim2025learning}.
Compared with pixel-level supervision, this setting reduces annotation cost and enables training on larger clinical datasets where dense lesion or change masks are often unavailable.
Pair-level classifiers typically rely on direct input fusion or Siamese encoders to learn global change representations, without explicit spatial supervision. This creates a supervision gap between the coarse pair-level labels used during training and the fine-grained spatial changes that determine the label. As a result, models may rely on spurious image differences rather than disease-related structural changes. This limits their clinical applicability, as clinicians need visual evidence to assess whether a prediction is based on meaningful patterns.
Post-hoc explainability methods, such as Grad-CAM~\cite{selvaraju2020grad}, have been explored to recover spatial evidence from pair-level classifiers~\cite{zeghlache2025deep}. However, these maps are often coarse and may highlight non-pathological inter-visit differences, including imaging noise, motion artifacts, device-specific variation, or registration errors. Distinguishing such confounders from true disease-related changes remains a key challenge in longitudinal OCT. 

In contrast, methods that use pixel-level annotations provide more direct insight into where change occurs and can therefore better capture clinically meaningful patterns. Methods in this category use different forms of spatial supervision, such as bounding boxes to restrict change detection to a specific region of interest~\cite{dehaghanirepresentation}, or lesion-specific annotations~\cite{kamraoui2022longitudinal}. Although such annotations can improve spatial interpretability and support clinical decision-making, they are costly to obtain and can reduce scalability. Moreover, the detected changes may be constrained by the anatomical regions, lesion types, or diseases represented during training, which can limit applicability to unseen change scenarios.

In this work, we address these challenges by proposing LesionTrace, a weakly supervised framework for lesion-grounded change detection in longitudinal retinal OCT B-scans. LesionTrace predicts the direction of disease activity change while providing spatial evidence of how pathology has evolved across visits.
LesionTrace learns approximate per-visit lesion maps using pseudo-lesion supervision from a pretrained prototypical model and pair-level change labels, encouraging the model to focus on disease-related structural abnormalities. These maps are used to compute lesion-grounded change representations and lesion-change maps, providing more transparent local evidence than conventional pair-level classifiers. To capture disease activity beyond localized lesion changes, LesionTrace further combines local lesion-grounded representations with a global pair-level representation to support change classification and fine-grained lesion-change localization.

We evaluated LesionTrace on a longitudinal nAMD change detection dataset and compared it against current state-of-the-art change detection baselines. LesionTrace achieved the best change localization performance and showed better cross-dataset generalization than baselines, suggesting that it captures transferable patterns of lesion change.
The main contributions of this work are as follows:
\begin{itemize}

\item We introduce LesionTrace, a weakly supervised framework for lesion-grounded change detection that bridges scalable pair-level disease-activity classification and spatially grounded evidence. LesionTrace decomposes lesion evolution into changes within persistent lesion regions and newly appearing or resolving lesion activity.

\item We introduce a directional loss that structures the global change representation according to disease reduction, stability, and worsening, providing complementary visit-level context for change classification.

\item We demonstrate that LesionTrace improves per-visit lesion localization and pair-level lesion-change localization, while generalizing to an unseen nAMD population and an unseen retinal disease.

\end{itemize}

\section{Related Work}\label{sec:related_work}
\subsection{Fusion-based Change Detection}
A straightforward family of approaches for change detection is fusion-based modeling, inspired by video processing~\cite{karpathy2014large}. In early fusion, the two input images are concatenated along the channel dimension and jointly processed by a single network. However, early fusion has some limitations for medical change detection: merging inputs at the pixel level limits the ability to characterize each visit independently, increases sensitivity to misalignment, and may encourage the model to learn input-order artifacts rather than true change direction.

In contrast, late fusion using Siamese networks processes each input independently through a shared-weight feature extractor before comparing the resulting feature representations.
Siamese networks were first introduced for signature verification~\cite{bromley1993signature} and later became widely used for learning similarity-preserving representations in tasks such as face verification~\cite{hadsell2006dimensionality}. By comparing images at the feature level, such architectures can reduce sensitivity to local noise and small misalignments compared with early pixel-level fusion.
As a result, late-fusion has become a common design choice for change detection in both natural~\cite{daudt2018fully,rs15071860,KATTENBORN202124} and medical images~\cite{li2020siamese, kim2023learning, kim2025learning, li2020automated, mbakwe2023hierarchical}.
The representational capacity of Siamese change detection models has been further enhanced by advances in feature extraction, most notably the introduction of Vision Transformers~(ViTs)~\cite{dosovitskiy2020image}. 
Mbakwe et al.~\cite{mbakwe2023hierarchical} proposed CheXRelFormer, which uses hierarchical transformers and a difference module to compute multi-level feature differences across chest X-ray pairs, with attention maps showing a focus on anatomically relevant regions. However, attention-based explanations can be noisy or diffuse.

To obtain stronger spatial localization, other methods rely on region- or pixel-level supervision. For instance, Dehaghani et al.~\cite{dehaghanirepresentation} used a pretrained DEtection TRansformer~(DETR)~\cite{carion2020end} to detect anatomical regions and extract region-level visual features, which were then compared to estimate differences between two chest X-ray images. Karwande et al.~\cite{karwande2022chexrelnet} proposed CheXRelNet, which uses bounding-box annotations of anatomical regions and graph attention networks to model intra- and inter-image dependencies for chest X-ray change detection. Kamraoui et al.~\cite{kamraoui2022longitudinal}, on the other hand, used pixel-level annotations to detect and segment new multiple sclerosis lesions in longitudinal MRI.
While manual region- and pixel-level supervision can provide strong spatial localization of pathological change, it is labor-intensive and expensive, limiting its scalability and applicability to broader clinical datasets.

\subsection{Change Detection Solutions for Longitudinal Retinal OCT}\label{sec:mario_solutions}
The monitoring age-related macular degeneration progression in optical coherence tomography~(MARIO) challenge~\cite{zeghlache2025deep} provided a benchmark for retinal OCT change detection and demonstrated the effectiveness of pair-level learning for predicting AMD evolution between visits. The submitted solutions mainly followed fusion-based designs, using either CNN-based or transformer-based feature extractors.
Bekkers et al.~\cite{bekkers2024exploring}, Huber et al.~\cite{huber2024monitoring}, and Zhang et al.~\cite{zhang2024patch} proposed Siamese networks using ResNet-18, ViT-Base, and ResNet-50 as feature extraction backbones, respectively. The visit-level embeddings were then concatenated and used for change classification. Yi Ding~\cite{ding2024ai} used a ConvNeXt-Large model~\cite{woo2023convnext,5206848} for feature extraction and combined the visit-level embeddings with their absolute difference before classification. This combination allowed the proposed model to encode temporal differences between the two OCT scans.
Yiding Hao~\cite{hao2024deep} also used ConvNeXt-Large~\cite{woo2023convnext} to extract per-visit features, followed by a multi-head attention module~\cite{vaswani2017attention} before feature concatenation and classification.

Several MARIO solutions further relied on retinal foundation models or OCT-specific pretraining.
Emre et al.~\cite{emre2024automatic} proposed two networks: SiamRETFound, a Siamese ViT-based model initialized with RetFound~\cite{zhou2023foundation}, a retinal foundation model pretrained on OCT images using masked autoencoding, and SWINBiomarker\footnote{For clarity, we refer to this method as SWINBiomarker throughout the paper.}, a Swin Transformer~\cite{liu2021swin} initialized on public OCT classification datasets and fine-tuned for biomarker detection on OLIVES~\cite{prabhushankar2022olives}. These pretraining strategies provide retinal-domain or biomarker-aware features for change classification.

Some methods further incorporated attention or cross-attention modules to model interactions between visits. Beltr\'an-Carrero et al.~\cite{beltran2024classification} proposed another RetFound-based network, where visit-level embeddings are passed through a bidirectional cross-attention module to aggregate information across time points before classification. Budimir et al.~\cite{budimir2024modular} used a similar feature extraction strategy, but applied multi-head cross-attention to patch embeddings from paired B-scans before classification.

Although MARIO solutions achieved strong pair-level classification performance, they do not explicitly learn spatial representations of lesion evolution. Instead, spatial localization is typically obtained through post-hoc explainability such as Grad-CAM~\cite{selvaraju2020grad,budimir2024modular} and occlusion maps~\cite{emre2024automatic}. However, these post-hoc maps are not explicitly trained to separate disease-related change from non-pathological inter-visit variation, limiting their reliability for spatially explaining longitudinal OCT change predictions.

\section{Method}\label{sec:methods}

\begin{figure*}
\centering
\includegraphics[width=0.8\linewidth]{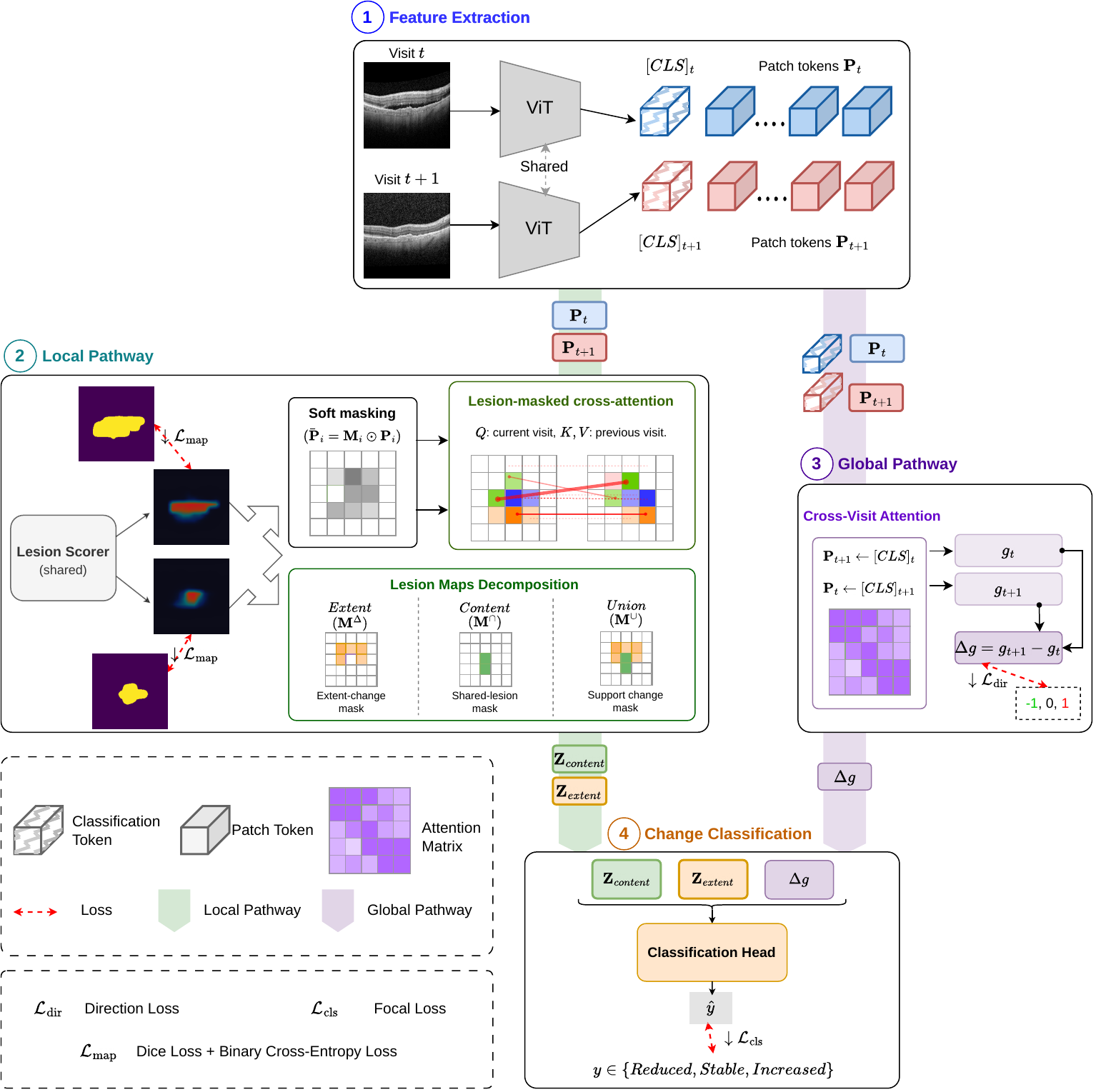}
\caption{
Overview of LesionTrace. 
The two OCT B-scans, \(x_t\) and \(x_{t+1}\), are first processed by a Siamese network with a shared ViT backbone, producing a classification token~(\([\text{CLS}]\)) and patch embeddings for each B-scan. 
Within the local pathway, the lesion scorer, supervised by \(\mathcal{L}_{\text{map}}\), produces visit-level lesion maps \(\mathbf{M}_t\) and \(\mathbf{M}_{t+1}\), highlighting clinically relevant regions for cross-visit comparison. 
The local pathway uses these maps to decompose lesion change into content \(\mathbf{M}^{\cap}\) and extent \(\mathbf{M}^{\Delta}\) maps. 
The global pathway conditions each visit-level \([\text{CLS}]\) token on the patch embeddings of the other visit using cross-attention. 
The resulting difference between the conditioned \([\text{CLS}]\) representations serves as the global change vector \(\Delta\mathbf{g}\), which is projected onto a disease-activity axis \(\hat{\mathbf{d}}\) and supervised by \(\mathcal{L}_{\text{dir}}\). 
The classification head combines the local and global representations to predict the disease-activity change label \(\hat{y} \in \{\text{Reduced}, \text{Stable}, \text{Increased}\}\), supervised by \(\mathcal{L}_{\text{cls}}\). 
}
\label{fig:LesionTrace}
\end{figure*}

LesionTrace, illustrated in Fig.~\ref{fig:LesionTrace}, is a fully automated framework for disease-activity change detection and lesion localization in longitudinal retinal OCT B-scans. The proposed model predicts the direction of disease-activity change and produces per-visit lesion maps and pair-level lesion-change maps.

LesionTrace consists of four complementary modules. First, a shared ViT-based feature extractor encodes each B-scan into visit-level and patch-level embeddings~(Section~\ref{sec:feat}). These representations are then processed at two levels of granularity. The \textit{local pathway}~(Section~\ref{sec:local}) operates on patch embeddings and uses weak per-visit pseudo-lesion supervision to focus the model on pathology-related regions. It also decomposes lesion evolution into \textit{content} and \textit{extent} of change to separately model persistent and changing lesion activity.
In parallel, the \textit{global pathway}~(Section~\ref{sec:global}) models broader visit-level context that may not be fully captured by local lesion representations alone. The global representation is further structured by a directional loss according to disease reduction, stability, and worsening. Finally, the \textit{change classification} module~(Section~\ref{sec:classification}) combines the local lesion-grounded representations with the global one to predict the disease-activity change label.
The following sections describe each module in detail.

\subsection{Feature Extraction}\label{sec:feat}
Given a pair of 2D retinal OCT B-scans \(\{x_t, x_{t+1}\} \in \mathbb{R}^{W \times H \times C}\) 
acquired from the same eye at two consecutive time points \(t\) and \(t+1\), LesionTrace extracts features from both visits using ViT encoder with shared weights, in a Siamese style architecture. 
Each B-scan is partitioned into non-overlapping patches of size \(p \times p\), resulting in 
\(N = HW/p^2\) patch embeddings \(\mathbf{P}_i \in \mathbb{R}^{N \times D}\), where \(i \in \{t,t+1\}\), \(D\) is the embedding dimension, and \(W\), \(H\), and \(C\) denote the image width, height, and channels, respectively.
The patch embeddings retain spatially localized information and are used by the local pathway to detect lesion-related changes between visits. In addition, the ViT encoder produces a visit-level classification token, denoted by \(\mathbf{c}_i \in \mathbb{R}^{D}\), which summarizes the overall information of each B-scan. This token, also known as \([\text{CLS}]\), is used by the global pathway to learn pair-level change representations.

\subsection{Local Pathway}\label{sec:local}
The local pathway is designed to identify lesion-related changes at the patch level across visits. To this end, weak pseudo-lesion supervision encourages the model to focus on pathology-related patch tokens and provides the spatial basis for decomposing local changes.
This process begins by applying a shared \textit{lesion scorer} to the sequence of patch embeddings from each B-scan. The lesion scorer estimates a pathology-relevance score for each patch that results in a per-visit lesion activation map \(\mathbf{M}_i \in [0,1]^{\sqrt{N} \times \sqrt{N}}\). 

\(\mathbf{M}_i\) is supervised using the pseudo-lesion mask \(\tilde{\mathbf{M}}_i\), which is generated by an independently pretrained prototype-based B-scan classifier, denoted by \(f_{\theta}^{\mathrm{proto}}\). This classifier is trained independently of LesionTrace on a B-scan classification dataset using only image-level labels, allowing it to learn representative pathology-related prototypical patterns. Each B-scan \(x_i\) in the change detection dataset is then processed by \(f_{\theta}^{\mathrm{proto}}\), and the corresponding top-\(k\) prototype activation maps are aggregated and thresholded to obtain the coarse pseudo-lesion mask \(\tilde{\mathbf{M}}_i\)~(See Section~\ref{sec:psudo-mask}).
LesionTrace optimizes \(\mathbf{M}_i\) using the map supervision loss \(\mathcal{L}_{\text{map}}\), which combines Dice and binary cross-entropy losses to account for class imbalance between lesion and background regions. At inference, LesionTrace operates independently of \(f_{\theta}^{\mathrm{proto}}\) and does not require pseudo-lesion masks.

Next in the local pathway, the predicted lesion maps are used to compute lesion-weighted patch embeddings for each visit, \(\bar{\mathbf{P}}_i = \mathbf{M}_i \odot \mathbf{P}_i\), thereby emphasizing patches with higher pathology relevance score. Cross-attention is then applied between \(\bar{\mathbf{P}}_t\) and \(\bar{\mathbf{P}}_{t+1}\), to softly align lesion-relevant patches across visits, by retrieving a weighted combination of patches from visit \(t\), conditioned on each patch from visit \(t+1\):
\begin{equation}
\begin{aligned}
\mathbf{A}_{t\leftarrow {t+1}}
&=
\mathrm{CA}
\left(
Q=\bar{\mathbf{P}}_{t+1},
K=\bar{\mathbf{P}}_{t},
V=\bar{\mathbf{P}}_{t}
\right).
\end{aligned}
\label{eq:cross_attn_residual}
\end{equation}
where \(\mathrm{CA}(Q,K,V)\) denotes cross-attention with query \(Q\), key \(K\), and value \(V\).
The residual embedding,
\(\mathbf{R}_{t+1} =
\bar{\mathbf{P}}_{t+1} - \mathbf{A}_{t\leftarrow {t+1}}\), captures the remaining lesion-related information at visit \(t+1\) after subtracting the cross-visit matched representation from visit \(t\).

In the final step of the local pathway, we derive maps from the two predicted lesion maps to capture complementary aspects of lesion change. The content mask, defined as the intersection of the per-visit lesion maps,
\(\mathbf{M}^{\cap} = \min(\mathbf{M}_t,\mathbf{M}_{t+1})\), identifies lesion regions shared by both visits. Although these regions remain spatially present at both time points, their internal appearance or activity may still change.
The extent mask, defined as the difference between the soft union and content maps,
\(\mathbf{M}^{\Delta} = \mathbf{M}^{\cup} - \mathbf{M}^{\cap}\), identifies regions where lesion presence differs between visits, corresponding to newly appearing or resolving lesion activity. Here, \(\mathbf{M}^{\cup} = \max(\mathbf{M}_t,\mathbf{M}_{t+1})\) denotes the soft union map.
Using \(\mathbf{M}^{\cap}\) and \(\mathbf{M}^{\Delta}\), we decompose the residual representation \(\mathbf{R}_{t+1}\) into content~(\(\mathbf{Z}_{\text{content}}\)) and extent~(\(\mathbf{Z}_{\text{extent}}\)) representations, which are further used in the classification module:
\begin{equation}
\mathbf{Z}_{\text{content}}=
\phi_{\text{content}}
\left(
\frac{(\mathbf{M}^\cap)^\top \mathbf{R}_{t+1}}
     {\|\mathbf{M}^\cap\|_1 + \epsilon}
\right),
\label{eq:local_change_content}
\end{equation}
\begin{equation}
\mathbf{Z}_{\text{extent}}=
\phi_{\text{extent}}
\left(
\frac{(\mathbf{M}^\Delta)^\top \mathbf{R}_{t+1}}
     {\|\mathbf{M}^\Delta\|_1 + \epsilon}
\right).
\label{eq:local_change_extent}
\end{equation}
where \(\phi_{\text{content}}\) and \(\phi_{\text{extent}}\) denote separate projection heads.

\subsection{Global Pathway}\label{sec:global}
The global pathway captures visit-level context beyond the lesion-focused local pathway. While local lesion-grounded representations emphasize pathology-related patch-level changes, broader structural patterns within the retinal tissue may also contribute to disease-activity assessment. The global pathway therefore models contextual changes between visits using visit-level representations.
To this end, each visit-level \([CLS]\) token attends to the patch embeddings of the other visit. This cross-visit attention allows the global representation of one B-scan to be conditioned on patch-level information from the paired B-scan, resulting in more change-aware representations:
\begin{equation}
\begin{aligned}
\mathbf{c}_{j \leftarrow i}
&=
\mathrm{CA}
\left(
Q=\mathbf{c}_i,
K=\mathbf{P}_j,
V=\mathbf{P}_j
\right), \\[4pt]
& \quad i,j \in \{t,t+1\},\ i \neq j.
\end{aligned}
\label{eq:global_cross_attn}
\end{equation}
The conditioned \([\text{CLS}]\) tokens are then added to the original ones, \(\mathbf{g}_t = \mathbf{c}_t + \mathbf{c}_{t+1 \leftarrow t}\), \(\mathbf{g}_{t+1} = \mathbf{c}_{t+1} + \mathbf{c}_{t\leftarrow {t+1}}\), and their difference defines the global change representation \(\Delta\mathbf{g} = \mathbf{g}_{t+1} - \mathbf{g}_t\). Although \(\Delta\mathbf{g}\) captures pair-level contextual differences between visits, it is not explicitly constrained to reflect the direction of disease activity change. We therefore introduce a \textit{directional loss} that acts directly on \(\Delta\mathbf{g}\), encouraging it to align with a learned disease-activity axis. A learned vector \(\mathbf{d} \in \mathbb{R}^{D}\) is normalized as \(\hat{\mathbf{d}} = \mathbf{d}/\|\mathbf{d}\|_2\), and the global change vector \(\Delta g\) is projected onto this axis and squashed to \([-1,1]\): \(s = \tanh(\langle \Delta\mathbf{g}, \hat{\mathbf{d}} \rangle)\).
Intuitively, \(\hat{\mathbf{d}}\) defines a single learned direction in feature space along which disease severity is expected to vary, allowing the high-dimensional change vector \(\Delta\mathbf{g}\) to be reduced to a single, clinically  scalar of progression.
We encode the change direction as \(y^{\mathrm{dir}}\in\{-1,0,+1\}\) for Reduced, Stable, and Increased, respectively. The directional loss is defined as:
\begin{equation}
\mathcal{L}_{\mathrm{dir}} =
\begin{cases}
(s-y^{\mathrm{dir}})^2, & y^{\mathrm{dir}} \in \{-1,+1\}, \\[3pt]
\mathbbm{1}(|s| \ge m)s^2, & y^{\mathrm{dir}} = 0.
\end{cases}
\label{eq:dir_loss}
\end{equation}
where \(m\) is a margin for Stable cases to prevent penalizing samples whose projected change lies within \([-m,m]\), allowing small feature variations that do not correspond to clinically meaningful progression.

\subsection{Change Classification}\label{sec:classification}
The change classification module combines the complementary evidence from the local and global pathways to predict the overall direction of disease activity change. The local representations provide lesion-grounded evidence of spatial lesion evolution, while the global representation provides broader visit-level context.
For this purpose, the projected local change representations, \(\mathbf{Z}_{\text{content}}\) and \(\mathbf{Z}_{\text{extent}}\), are concatenated with the global change representation \(\Delta\mathbf{g}\) and passed to the classification head to predict the disease activity change label \(\hat{y}\).

To address the inherent class imbalance in change detection tasks, we use focal loss~\cite{lin2017focal} as the classification loss, \(\mathcal{L}_{\text{cls}}\). The total training objective combines the classification, lesion map supervision, and directional losses as \(\mathcal{L} = \mathcal{L}_{\text{cls}} + \lambda_{\text{map}}\mathcal{L}_{\text{map}} + \lambda_{\text{dir}}\mathcal{L}_{\text{dir}}\), where \(\lambda_{\text{map}}\) and \(\lambda_{\text{dir}}\) are weighting coefficients selected through hyperparameter search, as described in Section~\ref{sec:implementation_details}.

\section{Experiments}\label{sec:experiments}
\subsection{Datasets}\label{sec:data}

We used four datasets with complementary roles for developing and evaluating LesionTrace. A mix of public AMD datasets was used exclusively to train the prototypical model, while a public longitudinal nAMD dataset was used to train LesionTrace for the main change detection experiments. The trained model was then evaluated on this public dataset, and two other private longitudinal datasets: one containing nAMD cases from a distinct patient population and one covering a different retinal disease. These datasets allow us to assess cross-dataset generalization and spatial localization performance.

\paragraph{\textbf{AMD-Mix.}}
AMD-Mix is an aggregated dataset including five publicly available datasets~\cite{gholami2020octid,kulyabin2024octdl,kermany2018identifying,duke,noor} as listed in Table~\ref{tab:AMD-Mix}. This dataset includes normal control samples and diverse AMD-related disease presentations, including early AMD, intermediate AMD, and choroidal neovascularization~(CNV). AMD-Mix is used exclusively to train the prototypical model.
For the train, validation, and test splits, we used the official splits when available. Otherwise, the data were split patient-wise into \(70\%\) training, \(15\%\) validation, and \(15\%\) test sets.    
\begin{table*}[ht]
\centering
\caption{Class distribution and data splits in the AMD-Mix dataset.}
\label{tab:AMD-Mix}
\resizebox{\textwidth}{!}{%
\begin{tabular}{@{}lllcccccc@{}}
\toprule
\multirow{2}{*}{\textbf{Dataset Name}} &
\multirow{2}{*}{\textbf{Included Classes}} &
\multirow{2}{*}{\textbf{AMD Stages}} &
\multicolumn{2}{c}{\textbf{Train}} &
\multicolumn{2}{c}{\textbf{Validation}} &
\multicolumn{2}{c}{\textbf{Test}} \\
\cmidrule(lr){4-5} \cmidrule(lr){6-7} \cmidrule(lr){8-9}
& & &
\textbf{AMD} & \textbf{Normal} &
\textbf{AMD} & \textbf{Normal} &
\textbf{AMD} & \textbf{Normal} \\
\midrule
\textbf{OCTID}~\cite{gholami2020octid}      
& AMD, NORMAL        
& Stage/subtype not specified        
& 30     & 115    & 8     & 29     & 17  & 62  \\

\textbf{OCTDL}~\cite{kulyabin2024octdl}     
& AMD, NORMAL        
& Mainly early/intermediate AMD      
& 848    & 226    & 201   & 54     & 181 & 52  \\

\textbf{Kermany}~\cite{kermany2018identifying} 
& CNV, NORMAL     
& Neovascular AMD-related CNV        
& 29,745 & 41,029 & 7,460 & 10,111 & 250 & 250 \\

\textbf{Duke}~\cite{duke}                   
& AMD, Control$^*$    
& Intermediate non-neovascular AMD        
& 160    & 69     & 54    & 23     & 54  & 23  \\

\textbf{NEH}~\cite{noor}                    
& CNV, NORMAL        
& Neovascular AMD-related CNV        
& 2,316  & 5,941  & 449   & 1,460  & 469 & 1,176 \\
\midrule
\rowcolor{gray!20}
\textbf{Total} 
& \multicolumn{1}{c}{-}
& \multicolumn{1}{c}{-}
& 33,099 & 47,380 & 8,172 & 11,677 & 971 & 1,563 \\
\bottomrule
\end{tabular}%
}
\vspace{2pt}
\begin{minipage}{\textwidth}
\footnotesize
$^*$ The NORMAL class in the Duke dataset is labeled as Control. 
\end{minipage}
\end{table*}

\paragraph{\textbf{MARIO.}}
The MARIO dataset~\cite{zeghlache2025deep} is a public longitudinal OCT dataset introduced as part of the MARIO challenge. The challenge comprised two tasks: classification of disease evolution between two consecutive 2D OCT B-scans~(Task~$1$), and prediction of future AMD evolution over three months in patients undergoing anti-VEGF therapy~(Task~$2$). 
In our experiments, we focus on Task~$1$, a pairwise B-scan classification task with four classes: Reduced, Stable, Increased, and Un.
The Un class covers pairs that could not be reliably labeled by expert readers due to noise or insufficient image quality. We exclude this class and focus on the three clinically meaningful change categories. The training set consists of $13,201$ B-scan pairs from $68$ patients, the validation set contains $6,495$ pairs from $34$ patients, and the test set includes $7,839$ pairs from $34$ patients. All OCT volumes were acquired using a Spectralis device~(Heidelberg Engineering, Germany) and longitudinal volumes were anatomically aligned automatically using the \textit{follow-up mode} of the device.
The average follow-up duration, calculated as the time between the first and last visit, is \(379.10\) days, providing a longitudinal monitoring period of approximately one year.

\paragraph{\textbf{TREND.}}
The TReat and extEND~(TREND) dataset~\cite{silva2018treat} 
comes from a 12-month, multi-center, interventional study assessing the efficacy and safety of T\&E vs. monthly $0.5$ mg ranibizumab intravitreal injections in patients with newly diagnosed nAMD. 
For our experiments, we limit the data to a subset of patients from the T\&E arm, as it reflects the variable monitoring intervals similar to MARIO's dataset. Thus, the dataset comprises $1645$ OCT volumes acquired by a Spectralis device~(Heidelberg Engineering, DE), with $49$ B-scans per volume, from $176$ patients.
Pairs are constructed from consecutive visits by matching the central B-scan at visit \(t\) with the corresponding one at visit \(t+1\). The average inter-visit interval was \(149.4\) days, yielding \(1469\) B-scan pairs.
This dataset carries no pair-level change labels and is used exclusively for lesion localization quality evaluation and generalization on an unseen nAMD population.

\paragraph{\textbf{CSC.}}
The central serous chorioretinopathy~(CSC) dataset is a private longitudinal dataset from a clinical study on the eponymous disease at the Department of Ophthalmology, Medical University of Vienna~\cite{gerendas2018correlation}, comprising $234$ OCT volumes from $43$ patients. All volumes were acquired using a Spectralis device~(Heidelberg Engineering, DE), with \(49\) B-scans per volume. Follow-up visits were scheduled at fixed \(42\)-day intervals. Pairs are constructed following the same strategy as in the TREND dataset, by matching the central B-scan across consecutive visits, resulting in \(184\) B-scan pairs.
Although nAMD and CSC are developed due to different underlying causes, they share several biomarkers on OCT B-scans, including SRF and pigment epithelial detachments~(PED)~\cite{nkrumah2020biomarkers, cho2010optical}.
This similarity allows us to evaluate if the change detection model trained on nAMD can generalize to CSC without fine-tuning. 
Similar to TREND, this dataset carries no pair-level change labels.

\subsection{Evaluation procedure}

\paragraph{Baselines.}\label{baselines}
For comparison, we selected representative baselines with publicly available implementations, including cross-domain change detection models and solutions from  MARIO challenge, as described in Section~\ref{sec:mario_solutions}. Specifically, we compared against CheXRelFormer~\cite{mbakwe2023hierarchical} and the methods proposed by Bekkers et al.~\cite{bekkers2024exploring}, Huber et al.~\cite{huber2024monitoring}, Zhang et al.~\cite{zhang2024patch}, Yi Ding~\cite{ding2024ai}, Yiding Hao~\cite{hao2024deep}, Emre et al.~\cite{emre2024automatic}, Beltr\'an-Carrero et al.~\cite{beltran2024classification}, and Budimir et al.~\cite{budimir2024modular}. For Emre et al.~\cite{emre2024automatic}, we include both SiamRETFound and SWINBiomarker.

To increase architectural diversity, since most baselines use a late-fusion Siamese design, we additionally include an early-fusion RetFound baseline. In this baseline, the two input images are concatenated along the channel dimension and jointly processed by RetFound, and the resulting \([\mathrm{CLS}]\) token is used for change classification. This provides a direct early-fusion counterpart to the SiamRETFound late-fusion model~\cite{emre2024automatic}.

\paragraph{Change detection.}
All models were trained and evaluated on the official splits of the MARIO dataset for three-class change detection. Following the MARIO evaluation protocol, the classification performance is reported using macro F1-score, Kendall rank correlation~(RK)~(measuring ordinal consistency between predicted and ground-truth change labels), and specificity.  We also used bootstrapping with $1000$ replicates to estimate the variance in model performance.

\paragraph{Change localization.}
In the absence of manual annotations to evaluate visit-level lesion and pair-level change at the pixel level, we utilized automated segmentation methods as a principled proxy for approximating lesion locations at each visit.
While preliminary experiments showed that segmentation-derived change maps are not competitive as a standalone change detection method~(F1$\sim0.40$ after threshold optimization), qualitative evaluation confirmed they are reliable enough to serve as a coarse reference signal for evaluating the overall localization of changes.
The resulting segmentation-derived masks allow us to assess whether the predicted per-visit lesions and change maps approximately align with clinically meaningful biomarkers and visually apparent changes, particularly those reflected by changes in lesion area.

Accordingly, for both TREND and CSC, we applied a multi-lesion segmentation model~\cite{11186218} to generate per-B-scan binary reference masks covering all supported lesion types. To generate the reference change masks, the B-scan pairs and their corresponding lesion masks were spatially aligned across visits using retinal layer-based registration, with layer segmentations obtained from~\cite{11186218}. For each aligned pair, we define the visit-level reference masks \(\mathbf{S}_t\) and \(\mathbf{S}_{t+1}\), and the pair-level reference change mask \(\mathbf{S}^{\Delta} = |\mathbf{S}_t - \mathbf{S}_{t+1}|\).

The visit-level reference masks are used to evaluate whether the lesion scorer outputs \(\mathbf{M}_t\) and \(\mathbf{M}_{t+1}\) align with pathological regions. For pair-level change localization, we evaluate the combined map \(\mathbf{M}^{\cup}\) against \(\mathbf{S}^{\Delta}\). We use \(\mathbf{M}^{\cup}\) as the representative pair-level change map because it integrates the complementary content and extent components into a single spatial output. This choice is further supported by the ablation experiments, which demonstrate the complementary contributions of these components to change localization.

For the baseline methods, we use GradCAM~\cite{selvaraju2020grad}, which is the method used in the literature~\cite{budimir2024modular}.
Thus, the explanation map for each input with respect to the predicted class is computed as \(\mathbf{GradCAM}_i = \mathrm{GradCAM}(f(x_i), \hat{y})\). For Siamese late-fusion methods, which do not explicitly produce spatial change maps, we use the absolute difference between the per-visit Grad-CAM maps as a proxy for pair-level change localization. This operation highlights regions where the model's spatial attributions differ between visits while suppressing regions with similar attribution patterns.
For quantitative evaluation, we compare the visit-level maps against the reference masks \(\mathbf{S}_i\), and the pair-level change maps against the reference change mask \(\mathbf{S}^{\Delta}\).
As evaluation metrics, we use the area under the precision-recall curve \((\mathrm{AUPRC})\) and Dice score at the threshold maximizing F1-score.

\paragraph{Ablation Studies.}\label{sec:ablations}
We ablated the contribution of the main components of LesionTrace: the supervision signals~(\(\mathcal{L}_{\text{map}}\) and \(\mathcal{L}_{\text{dir}}\)) and the change representations~(\(\mathbf{Z}_{\text{content}}\), \(\mathbf{Z}_{\text{extent}}\), and \(\Delta \mathbf{g}\)). All ablations evaluate the quality of the visit-level maps \(\mathbf{M}_i\) against the reference map \(\mathbf{S}_i\), pair-level change map \(\mathbf{M}^{\cup}\) against \(\mathbf{S}^{\Delta}\), and the classification performance.
In the ablations regarding change representations, both \(\mathcal{L}_{\text{map}}\) and \(\mathcal{L}_{\text{dir}}\) remained active, so that performance differences reflected the contribution of the learned representations rather than the supervision strategy.

\subsection{Implementation Details}\label{sec:imp_details}

\paragraph{General training setup.}
The input size was set to \(224 \times 224\) and the model was trained for $50$ epochs where the best model was selected based on the highest macro F1-score on the validation set. Method-specific hyperparameters, including number of input channels, optimizer, backbone initialization, learning-rate scheduler, and input-channel configuration, were set according to the corresponding publications and public repositories, with details available in our project repository. To ensure a fair and reproducible comparison, all methods use the same augmentation:~(brightness change, salt and pepper noise, rotation, eraser, horizontal flip, paired random crop, color jitter, random affine). Batch size and initial learning rate were selected for each method using hyperparameter search tuned against downstream classification. Since OCT B-scans are grayscale, the single-channel input was replicated three times if the models expect three-channel input.
All experiments were implemented in PyTorch 1.13.0 \cite{paszke2019pytorch} and conducted on an NVIDIA RTX A6000~(48GB VRAM).

\paragraph{LesionTrace architecture and training.}\label{sec:implementation_details}
LesionTrace used a ViT-Base backbone with number of channels $3$ and patch size~(p=16), yielding~(N=196) patch tokens of dimension \(D=768\). The backbone was initialized with the VisionFM version of RetFiner~\cite{fecso2025retfiner}, a vision-language model approach for refining OCT foundation models by leveraging paired OCT data and electronic health records.
The lesion scorer was shared across both visits and consists of LayerNorm, a linear projection from 768 to a bottleneck dimension of 64, a GELU activation, and a final linear layer that outputs one lesion logit per patch.
The lesion-masked cross-attention and global cross-attention modules use $8$ attention heads with dropout \(0.1\). The projection heads \(\phi_{\text{content}}\) and \(\phi_{\text{extent}}\) are implemented as separate stacks of a LayerNorm and a linear layer that project the pooled residual vectors to 32 dimensions.
LesionTrace was optimized using AdamW with an initial learning rate of \(\eta = 1 \times 10^{-6}\) and a cosine annealing schedule.
The loss coefficients \(\lambda_{\text{map}}=0.3\) and \(\lambda_{\text{dir}}=0.3\), as well as the directional loss margin \(m=0.2\), were selected by hyperparameter search on the MARIO validation set based on change classification performance.

\begin{figure}
    \centering

    \begin{subfigure}[t]{0.8\linewidth}
        \centering
        \includegraphics[width=\linewidth]{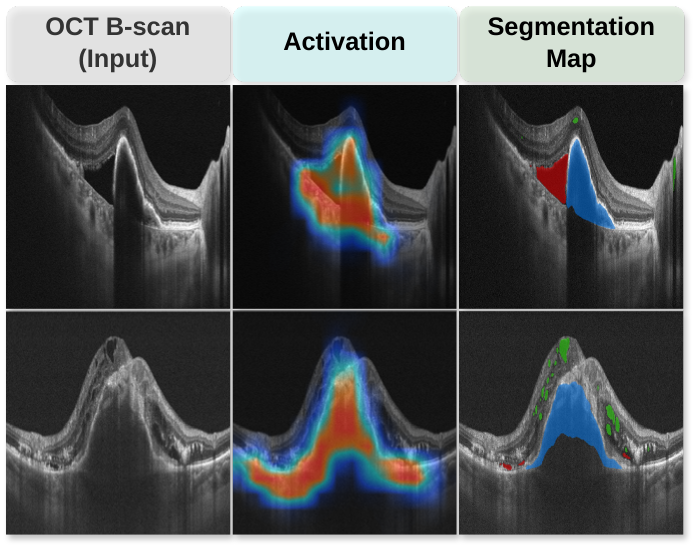}
        \caption{AMD-Mix}
        \label{fig:pipvit}
    \end{subfigure}

    \vspace{0.1em}

    \begin{subfigure}[t]{0.8\linewidth}
        \centering
        \includegraphics[width=\linewidth]{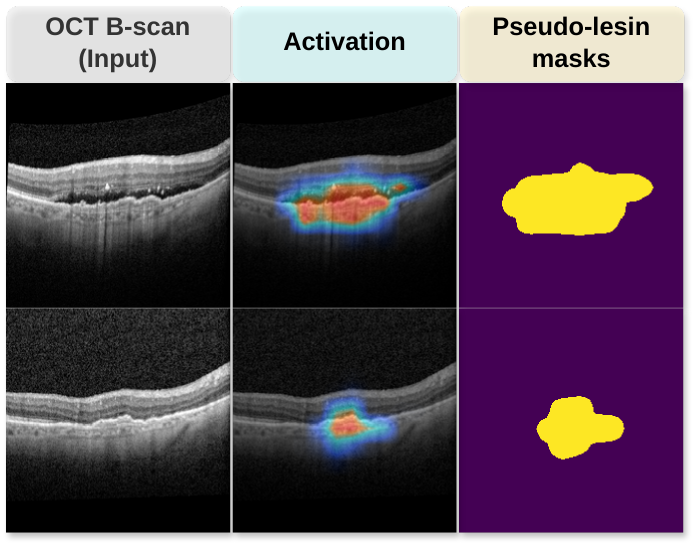}
        \caption{MARIO}
        \label{fig:pseudo-mask-mario}
    \end{subfigure}

    \caption{Pseudo-lesion mask generation for LesionTrace. 
   ~(a) Example aggregated AMD prototype activation maps from PiPViT~\cite{oghbaie2025pipvit} on AMD-Mix samples, shown with reference lesion masks from~\cite{11186218} for \colorbox{red!30}{SRF}, \colorbox{myblue!50}{PED}, and \colorbox{green!30}{IRF}. 
   ~(b) PiPViT is applied to MARIO training B-scans to generate per-visit pseudo-lesion masks by thresholding the aggregated activation maps of the top-$2$ AMD prototypes. LesionTrace is trained with these pseudo-lesion masks and pair-level change labels, while only LesionTrace is used at inference.}
    \label{fig:pseudo-mask}
\end{figure}

\paragraph{Pseudo-lesion mask generation.}\label{sec:psudo-mask}
For pseudo-lesion mask generation, we used PiPViT~\cite{oghbaie2025pipvit}, a prototypical B-scan classifier trained with image-level labels. PiPViT used a ViT-Base feature extractor with input size \(384 \times 384 \times 3\) and patch size \(32\), initialized with the weights of VisionFM version of RetFiner~\cite{fecso2025retfiner}. The model was trained as a binary classifier on AMD and healthy OCT B-scans from AMD-Mix~(see Section~\ref{sec:data}). It was first pretrained on AMD-Mix for \(5\) epochs following the multi-scale pretraining strategy described in~\cite{oghbaie2025pipvit}, and then fine-tuned for \(45\) epochs with a batch size of \(64\), an initial learning rate of \(6 \times 10^{-5}\), and a cosine learning rate schedule with \(5\) warm-up epochs. The trained classifier achieved F1-scores of \(0.996\) and \(0.989\) on the AMD-Mix validation and test sets, respectively.
To derive pseudo-lesion masks, we ranked pathology-associated prototypes by their activation frequency in correctly classified diseased samples from the AMD-Mix validation set. We retained the top-\(k\) prototypes and applied the trained classifier to all training B-scans in the MARIO dataset. The activation maps of the selected prototypes were aggregated using their corresponding classification-layer weights and thresholded to obtain binary pseudo-lesion masks \(\tilde{\mathbf{M}}_t\) and \(\tilde{\mathbf{M}}_{t+1}\).
We used \(k=2\), selected based on downstream change classification performance, and thresholded the aggregated activation map at \(0.1\), where the threshold was also selected by hyperparameter search. Example AMD-Mix samples, activated prototypes, and the corresponding generated pseudo-lesion masks are shown in Fig.~\ref{fig:pipvit}. Examples of top-$2$ aggregated prototype activation maps on the MARIO dataset and their corresponding pseudo-lesion masks are shown in Fig.~\ref{fig:pseudo-mask-mario}.

\section{Results}\label{sec:results}
\begin{figure*}
    \centering
    \includegraphics[width=0.95\linewidth]{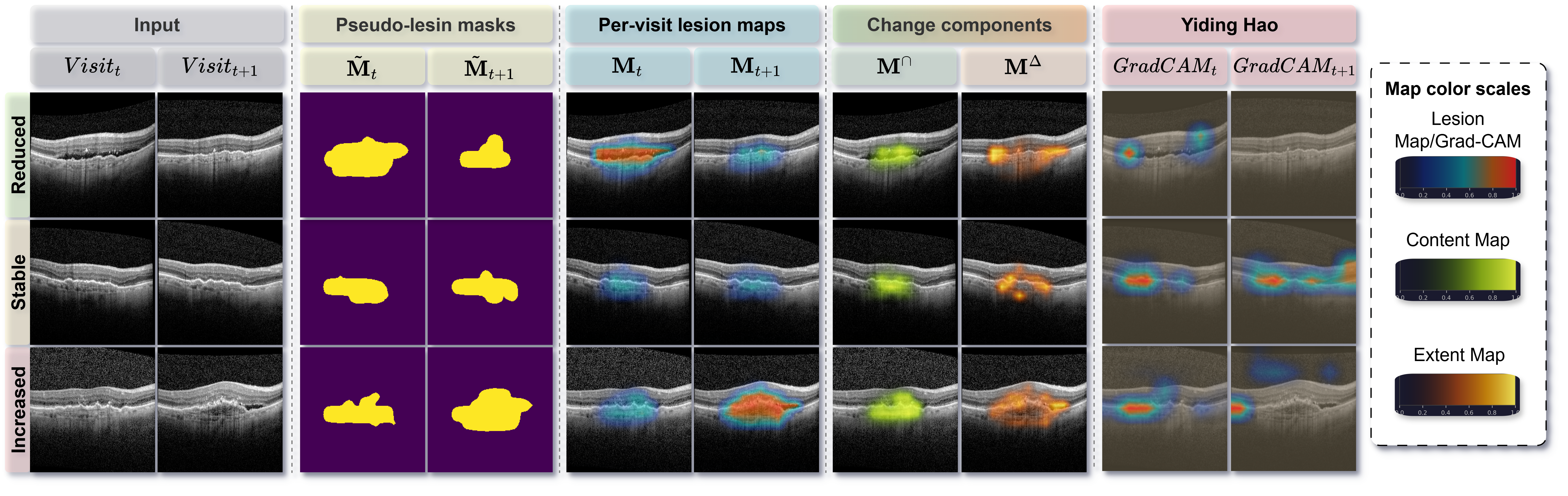}
    \caption{Qualitative comparison of LesionTrace and Grad-CAM explanations for baseline method on MARIO. LesionTrace produces per-visit lesion maps~($\mathbf{M}_t$ and $\mathbf{M}_{t+1}$), content change $\mathbf{M}^\cap$, and extent change $\mathbf{M}^\Delta$. For the baseline, Grad-CAM maps are computed with respect to the predicted class. Yiding Hao et al.~\cite{hao2024deep} is shown as the representative baseline.}
    \label{fig:LesionTrace-vis-mario}
\end{figure*}

\begin{figure*}
    \centering
    \includegraphics[width=0.95\linewidth]{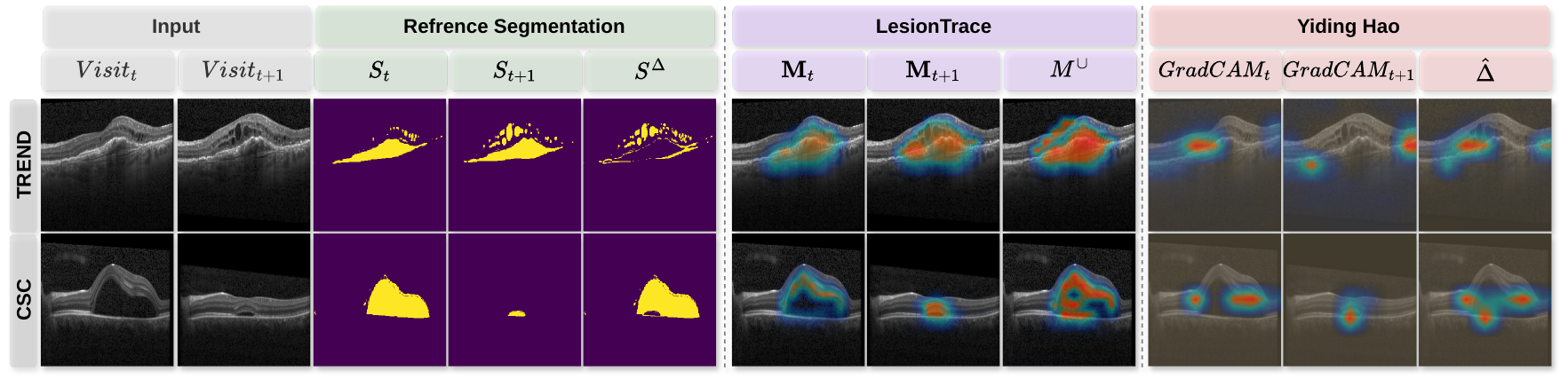}
    \caption{Qualitative comparison of LesionTrace and baselines on TREND and CSC. Spatial localization maps are shown alongside reference lesion maps $\mathbf{S}_t$, $\mathbf{S}_{t+1}$, and reference change mask $\mathbf{S}^{\Delta}$.}
    \label{fig:LesionTrace-vis-baselines-T-C}
\end{figure*}

\paragraph{Change Localization and Cross-Disease Generalization}
Figure~\ref{fig:LesionTrace-vis-mario} compares spatial outputs of LesionTrace with Grad-CAM explanations from the best-performing baseline for the change classification task. Qualitatively, the predicted visit-level maps~($\mathbf{M}_t$ and $\mathbf{M}_{t+1}$) are spatially coherent and concentrate around retinal abnormalities visible in the input B-scans. The corresponding change maps also show complementary behavior: \(\mathbf{M}^{\cap}\) mainly covers regions that remain active across visits, while \(\mathbf{M}^{\Delta}\) emphasizes areas where the visible pathology changes between the two B-scans.
In contrast, Grad-CAM maps are often coarse and diffuse, and frequently highlight clinically relevant regions only partially or predominantly in one visit. 
A similar pattern is observed in Fig.~\ref{fig:LesionTrace-vis-baselines-T-C}, which shows qualitative results on the TREND and CSC datasets together with reference segmentation masks.

\begin{figure*}[ht]
    \centering
    \begin{subfigure}[t]{0.48\linewidth}
        \includegraphics[width=\linewidth]{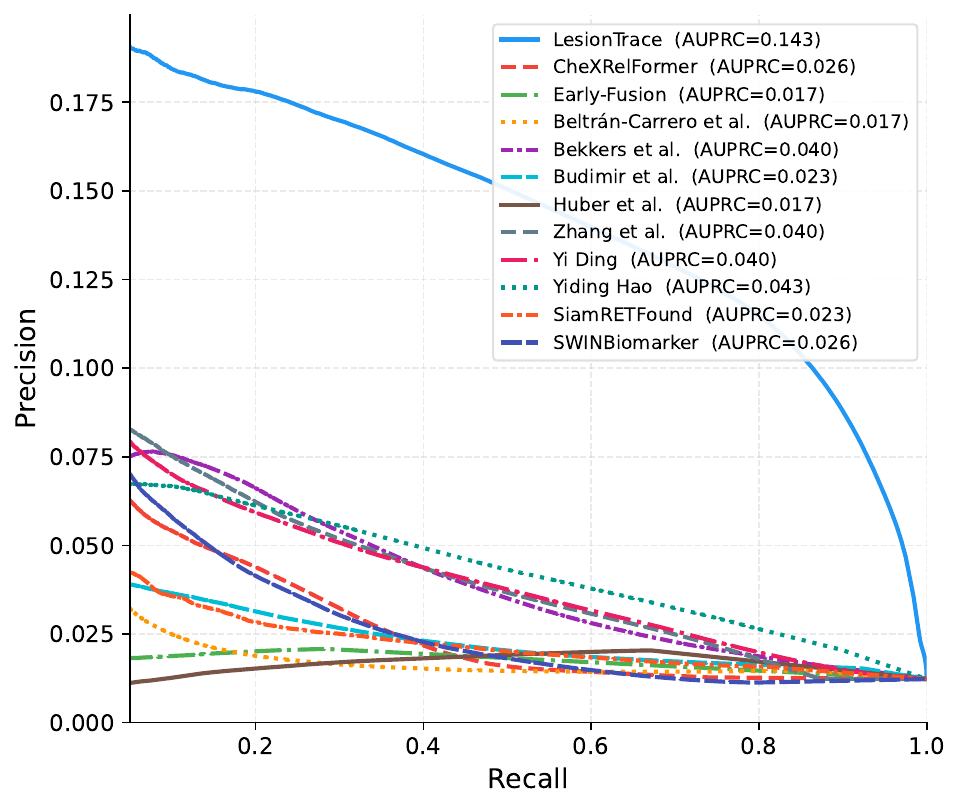}
        \caption{TREND.}
        \label{fig:trend}
    \end{subfigure}
    \hspace{0.02\linewidth}
    \begin{subfigure}[t]{0.48\linewidth}
        \includegraphics[width=\linewidth]{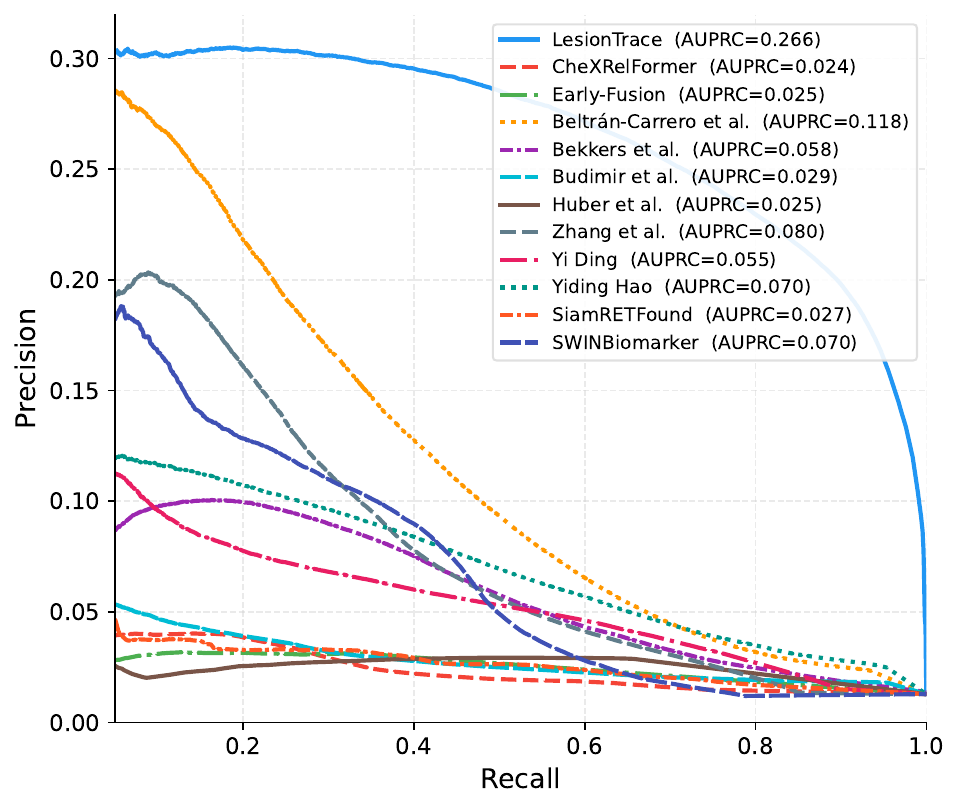}
        \caption{CSC.}
        \label{fig:csc}
    \end{subfigure}
    \caption{Precision-recall curves~(AUPRC) for LesionTrace and all baselines on TREND~(a) and CSC~(b) external evaluation datasets. Both plots evaluate the predicted change map against the reference change mask \(\mathbf{S}^{\Delta}\).}
    \label{fig:auprc_all}
\end{figure*}

To quantitatively assess these qualitative observations, we evaluated per-visit lesion localization and pair-level change localization against reference masks on TREND and CSC.
Table~\ref{tab:per_visit_localization} shows the results of  per-visit lesion localization where LesionTrace outperformed all baselines, achieving average visit-level AUPRC/Dice scores of \(0.473/0.541\) on TREND and \(0.545/0.585\) on CSC. Importantly, the predicted lesion maps remained consistent across both visits, providing a stable spatial basis for longitudinal comparison.
For pair-level change localization as shown in Fig.~\ref{fig:auprc_all}, LesionTrace achieved the highest AUPRC, with \(0.143\) on TREND and \(0.266\) on CSC. It substantially outperformed the strongest baseline on each dataset: Yiding Hao~\cite{hao2024deep} on TREND, with an AUPRC of \(0.043\), and Beltr\'{a}n-Carrero et al.~\cite{beltran2024classification} on CSC, with an AUPRC of \(0.118\). 

\begin{table*}[ht]
\centering
\caption{Per-visit lesion localization~(AUPRC / Dice) on TREND and CSC datasets. Best values per metric in \textbf{bold}, second best \underline{underlined}.}
\label{tab:per_visit_localization}
\resizebox{0.7\textwidth}{!}{%
\setlength{\tabcolsep}{4pt}
\begin{tabular}{llcccccccc}
\toprule
& & \multicolumn{4}{c}{TREND~(1469 pairs)} & \multicolumn{4}{c}{CSC~(184 pairs)} \\
\cmidrule(lr){3-6} \cmidrule(lr){7-10}
& & \multicolumn{2}{c}{$\mathbf{M}_t$} & \multicolumn{2}{c}{$\mathbf{M}_{t+1}$}
  & \multicolumn{2}{c}{$\mathbf{M}_t$} & \multicolumn{2}{c}{$\mathbf{M}_{t+1}$} \\
\cmidrule(lr){3-4} \cmidrule(lr){5-6} \cmidrule(lr){7-8} \cmidrule(lr){9-10}
& Model & AUPRC & Dice & AUPRC & Dice & AUPRC & Dice & AUPRC & Dice \\
\midrule
\multirow{4}{*}{\rotatebox{90}{\textit{CNN-Enc.}}}
& Yi Ding~\cite{ding2024ai}
  & 0.100 & 0.185 & 0.078 & 0.164
  & 0.083 & 0.169 & 0.028 & 0.081 \\
& Zhang et al.~\cite{zhang2024patch}
  & \underline{0.146} & \underline{0.251} & \underline{0.093} & \underline{0.200}
  & 0.161 & 0.286 & 0.055 & 0.167 \\
& Bekkers et al.~\cite{bekkers2024exploring}
  & 0.105 & 0.208 & 0.078 & 0.165
  & 0.111 & 0.243 & \underline{0.139} & \underline{0.265} \\
& Yiding Hao~\cite{hao2024deep}
  & 0.115 & 0.202 & 0.084 & 0.167
  & 0.112 & 0.201 & 0.036 & 0.102 \\
\midrule
\multirow{7}{*}{\rotatebox{90}{\textit{Transformer-Enc.}}}
& CheXRelFormer~\cite{mbakwe2023hierarchical}
  & 0.050 & 0.109 & 0.045 & 0.100
  & 0.030 & 0.071 & 0.015 & 0.037 \\
& Early fusion
  & 0.049 & 0.099 & 0.044 & 0.090
  & 0.037 & 0.081 & 0.016 & 0.035 \\
& Beltr\'{a}n-Carrero et al.~\cite{beltran2024classification}
  & 0.033 & 0.075 & 0.028 & 0.066
  & 0.089 & 0.188 & 0.027 & 0.072 \\
& Budimir et al.~\cite{budimir2024modular}
  & 0.061 & 0.125 & 0.058 & 0.115
  & 0.043 & 0.087 & 0.025 & 0.054 \\
& Huber et al.~\cite{huber2024monitoring}
  & 0.044 & 0.100 & 0.036 & 0.082
  & 0.035 & 0.080 & 0.023 & 0.057 \\
& SiamRETFound~\cite{emre2024automatic}
  & 0.044 & 0.086 & 0.035 & 0.070
  & 0.025 & 0.053 & 0.014 & 0.031 \\
& SWINBiomarker~\cite{emre2024automatic}
  & 0.056 & 0.127 & 0.026 & 0.058
  & \underline{0.164} & \underline{0.294} & 0.037 & 0.114 \\
\midrule
\rowcolor{gray!20}
& LesionTrace~(ours)
  & \textbf{0.478} & \textbf{0.544} & \textbf{0.467} & \textbf{0.537}
  & \textbf{0.538} & \textbf{0.573} & \textbf{0.551} & \textbf{0.597} \\
\bottomrule
\end{tabular}
}
\end{table*}

\paragraph{Change Detection}
Although the primary objective of LesionTrace is to provide spatially meaningful representations of lesion evolution, change classification remains an important component of the framework.
We report change classification performance on the MARIO test set in Table~\ref{tab:sota}. 
LesionTrace achieved F1-score of \(0.833\), demonstrating performance comparable to state-of-the-art baselines.
No statistically significant differences were found for top methods, including Yiding Hao~\cite{hao2024deep}, Beltr\'an-Carrero et al.~\cite{beltran2024classification}, and ours, LesionTrace.
The average performance gap relative to the best-performing model, Yiding Hao~\cite{hao2024deep}, is \(1.31\%\), but this difference was not statistically significant (McNemar's test, $p-value = 0.970$).

\begin{table*}
\centering
\caption{Change classification results on the MARIO test set. $95$\% confidence intervals from $1000$ bootstrap replicates are shown in parentheses.}
\label{tab:sota}
\begin{tabular}{clccc}
\toprule
& Model & F1~(macro) & RK corr. & Specificity \\
\midrule
\multirow{4}{*}{\rotatebox{90}{\textit{CNN-Enc.}}}
& Yi Ding~\cite{ding2024ai}
  & 0.827 \scriptsize{(0.815--0.839)}
  & 0.748 \scriptsize{(0.731--0.764)}
  & 0.903 \scriptsize{(0.896--0.910)} \\
& Zhang et al.~\cite{zhang2024patch}
  & 0.825 \scriptsize{(0.813--0.837)}
  & 0.750 \scriptsize{(0.733--0.766)}
  & 0.912 \scriptsize{(0.906--0.918)} \\
& Bekkers et al.~\cite{bekkers2024exploring}
  & 0.746 \scriptsize{(0.732--0.760)}
  & 0.643 \scriptsize{(0.624--0.661)}
  & 0.891 \scriptsize{(0.885--0.898)} \\
& Yiding Hao~\cite{hao2024deep}
  & 0.839 \scriptsize{(0.828--0.850)}
  & 0.761 \scriptsize{(0.745--0.778)}
  & 0.922 \scriptsize{(0.916--0.928)} \\
\midrule
\multirow{7}{*}{\rotatebox{90}{\textit{Transformer-Enc.}}}
& CheXRelFormer~\cite{mbakwe2023hierarchical}
  & 0.718 \scriptsize{(0.704--0.733)}
  & 0.601 \scriptsize{(0.580--0.621)}
  & 0.854 \scriptsize{(0.847--0.862)} \\
& Early fusion
  & 0.685 \scriptsize{(0.671--0.698)}
  & 0.545 \scriptsize{(0.526--0.563)}
  & 0.866 \scriptsize{(0.859--0.872)} \\
& Beltr\'{a}n-Carrero et al.~\cite{beltran2024classification}
  & 0.832 \scriptsize{(0.820--0.844)}
  & 0.758 \scriptsize{(0.742--0.774)}
  & 0.906 \scriptsize{(0.899--0.912)} \\
& Budimir et al.~\cite{budimir2024modular}
  & 0.782 \scriptsize{(0.768--0.795)}
  & 0.685 \scriptsize{(0.666--0.703)}
  & 0.891 \scriptsize{(0.884--0.897)} \\
& Huber et al.~\cite{huber2024monitoring}
  & 0.541 \scriptsize{(0.528--0.553)}
  & 0.390 \scriptsize{(0.370--0.411)}
  & 0.809 \scriptsize{(0.801--0.816)} \\
& SiamRETFound~\cite{emre2024automatic}
  & 0.586 \scriptsize{(0.571--0.601)}
  & 0.412 \scriptsize{(0.391--0.433)}
  & 0.810 \scriptsize{(0.803--0.818)} \\
& SWINBiomarker~\cite{emre2024automatic}
  & 0.796 \scriptsize{(0.783--0.808)}
  & 0.702 \scriptsize{(0.684--0.719)}
  & 0.892 \scriptsize{(0.885--0.899)} \\
\midrule
\rowcolor{gray!20}
& LesionTrace~(Ours)
  & 0.833 \scriptsize{(0.821--0.845)}
  & 0.754 \scriptsize{(0.737--0.770)}
  & 0.912 \scriptsize{(0.906--0.918)} \\
\bottomrule
\end{tabular}%
\end{table*}

\subsection{Ablation Studies}
\paragraph{Ablation of Supervision Signals.}
Table~\ref{tab:ablation_losses_full} presents the ablation study of the pseudo-lesion supervision loss \(\mathcal{L}_{\text{map}}\) and the directional loss \(\mathcal{L}_{\text{dir}}\) for spatial change localization on TREND and CSC datasets, and change classification on MARIO validation set.
The baseline model without either auxiliary loss~(variant~\circlelabel{a}) achieved near-zero spatial localization performance, with change-map AUPRC of $0.007$ on both TREND and CSC, while introducing \(\mathcal{L}_{\text{map}}\)~(variant~\circlelabel{b}) substantially improved change-map AUPRC to $0.110$ on TREND and $0.224$ on CSC. \(\mathcal{L}_{\text{map}}\) also resulted in better per-visit lesion localization, with average visit-level AUPRC of $0.518$ on TREND and $0.563$ on CSC. However, it did not affect MARIO classification performance over the baseline variant, with both variants achieving the same F1-score of $0.791$.
In contrast, adding \(\mathcal{L}_{\text{dir}}\) to variants~\circlelabel{a} and~\circlelabel{b} improved classification F1-score from $0.791$ to $0.798$ and from $0.791$ to $0.803$, respectively.
Although \(\mathcal{L}_{\text{dir}}\) produced meaningful change localization, its per-visit lesion maps remained less precise than those obtained with explicit lesion map supervision.
Thus, $\mathcal{L}_{\text{map}}$ alone yielded the most precise per-visit lesion maps,
whereas combining it with $\mathcal{L}_{\text{dir}}$ gave the highest pair-level change
localization on both TREND and CSC and the best classification performance on MARIO,
at the cost of a small decrease in per-visit localization.

\begin{table*}[t]
\centering
    \caption{Ablation study of auxiliary supervision losses across TREND, CSC, and validation set of MARIO. For TREND and CSC, we report AUPRC/Dice for spatial localization of visit-level lesion maps and pair-level change maps. For MARIO, we report change classification metrics with 95\% confidence intervals in parentheses. Best values per metric in \textbf{bold}, second best \underline{underlined}.~(\cmark\ = loss enabled; \xmark\ = loss disabled.)}
\label{tab:ablation_losses_full}
\resizebox{\textwidth}{!}{%
\begin{tabular}{c cc ccc ccc ccc ccc ccc}
\toprule
& & &
\multicolumn{6}{c}{TREND} &
\multicolumn{6}{c}{CSC} &
\multicolumn{3}{c}{MARIO~(Validation set)} \\
\cmidrule(lr){4-9} \cmidrule(lr){10-15} \cmidrule(lr){16-18}
& & &
\multicolumn{2}{c}{\(\mathbf{M}^\cup\)} &
\multicolumn{2}{c}{\(\mathbf{M}_t\)} &
\multicolumn{2}{c}{\(\mathbf{M}_{t+1}\)} &
\multicolumn{2}{c}{\(\mathbf{M}^\cup\)} &
\multicolumn{2}{c}{\(\mathbf{M}_t\)} &
\multicolumn{2}{c}{\(\mathbf{M}_{t+1}\)} &
& & \\
\cmidrule(lr){4-5} \cmidrule(lr){6-7} \cmidrule(lr){8-9}
\cmidrule(lr){10-11} \cmidrule(lr){12-13} \cmidrule(lr){14-15}
& \(\mathcal{L}_\text{map}\) & \(\mathcal{L}_\text{dir}\) &
AUPRC & Dice & AUPRC & Dice & AUPRC & Dice &
AUPRC & Dice & AUPRC & Dice & AUPRC & Dice &
F1~(macro) & RK corr. & Specificity \\
\midrule
\circlelabel{a}
& \xmark & \xmark
& 0.007 & 0.025 & 0.018 & 0.062 & 0.017 & 0.057
& 0.007 & 0.025 & 0.011 & 0.041 & 0.007 & 0.025
& 0.791 {\scriptsize(0.779--0.802)}
& 0.699 {\scriptsize(0.682--0.715)}
& \underline{0.894} {\scriptsize(0.888--0.900)} \\
\circlelabel{b}
& \cmark & \xmark
& \underline{0.110} & \underline{0.195}
& \textbf{0.521} & \textbf{0.555}
& \textbf{0.514} & \underline{0.548}
& \underline{0.224} & \underline{0.339}
& \textbf{0.554} & \textbf{0.577}
& \textbf{0.571} & \textbf{0.604}
& 0.791 {\scriptsize(0.780--0.803)}
& 0.699 {\scriptsize(0.682--0.715)}
& \underline{0.894} {\scriptsize(0.888--0.900)} \\
\circlelabel{c}
& \xmark & \cmark
& 0.083 & 0.152 & 0.209 & 0.294 & 0.195 & 0.281
& 0.202 & 0.299 & 0.355 & 0.444 & 0.353 & 0.437
& \underline{0.798} {\scriptsize(0.787--0.809)}
& \underline{0.707} {\scriptsize(0.690--0.723)}
& \textbf{0.896} {\scriptsize(0.890--0.902)} \\
\midrule
\rowcolor{gray!20}
\circlelabel{d}
& \cmark & \cmark
& \textbf{0.143} & \textbf{0.232}
& \underline{0.478} & \underline{0.544}
& \underline{0.467} & \textbf{0.537}
& \textbf{0.266} & \textbf{0.375}
& \underline{0.538} & \underline{0.573}
& \underline{0.551} & \underline{0.597}
& \textbf{0.803} {\scriptsize(0.792--0.814)}
& \textbf{0.718} {\scriptsize(0.702--0.733)}
& 0.892 {\scriptsize(0.886--0.898)} \\
\bottomrule
\end{tabular}%
}
\end{table*}

\paragraph{Ablation of Change Representation Components.}
We evaluated the contribution of the local change components \(\mathbf{M}^\cap\) and \(\mathbf{M}^\Delta\), together with the global change representation \(\Delta g\), by assessing their individual and combined effects on lesion change localization on TREND and CSC, and change classification on MARIO validation set.

Table~\ref{tab:ablation_change_respresentations} shows that the local change components alone~(variant~\circlelabel{1}) retained meaningful lesion change localization but exhibited reduced classification performance.
In contrast, the global change representation alone~(variant~\circlelabel{2}) achieved competitive classification performance but could not produce lesion or pair-level change maps.

\begin{figure}
    \centering
    \includegraphics[width=\linewidth]{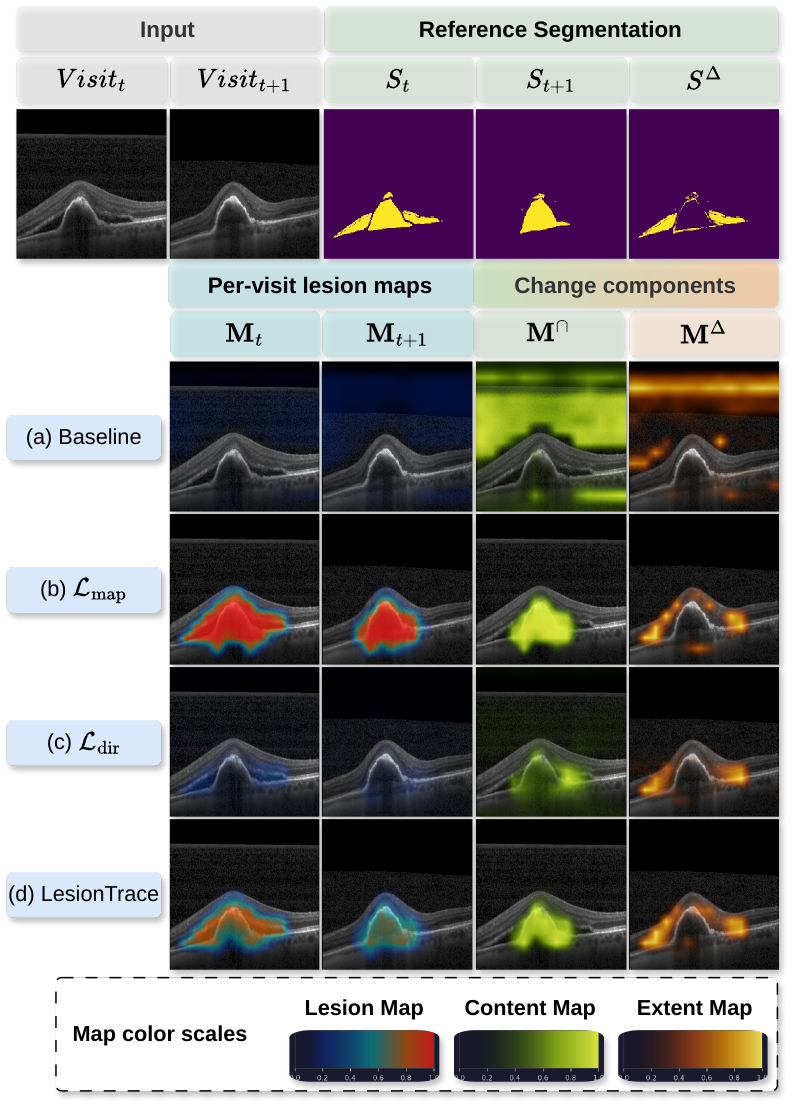}
    \caption{Qualitative effect of ablating the supervision signals on the TREND dataset. Without auxiliary losses, the baseline variant~(a) produces diffuse activations. Adding \(\mathcal{L}_{\text{map}}\)~(b) improves the spatial precision of visit-level lesion maps and better localizes shared lesion regions \(\mathbf{M}^{\cap}\). Adding \(\mathcal{L}_{\text{dir}}\)~(c) encourages localization of progression-relevant regions, reflected in the extent map \(\mathbf{M}^{\Delta}\). The LesionTrace model~(d), trained with both losses, produces the most precise lesion and change maps.}
\label{fig:qual_ablation}
\end{figure}

Comparing the content \(\mathbf{M}^\cap\) and extent \(\mathbf{M}^\Delta\) components individually further highlighted their complementary roles in capturing different spatial patterns of lesion change~(variants~\circlelabel{3} and ~\circlelabel{4}), with qualitative examples shown in Fig.~\ref{fig:qual_ablation}. The contribution of these two components differed across datasets: on CSC, the extent component \(\mathbf{M}^\Delta\) outperformed the content component \(\mathbf{M}^\cap\)  by \(+0.115\) AUPRC, whereas on TREND, \(\mathbf{M}^\cap\) outperformed \(\mathbf{M}^\Delta\) by \(+0.007\) AUPRC. 

\begin{figure}
    \centering
    \begin{subfigure}[t]{0.7\linewidth}
        \includegraphics[width=\linewidth]{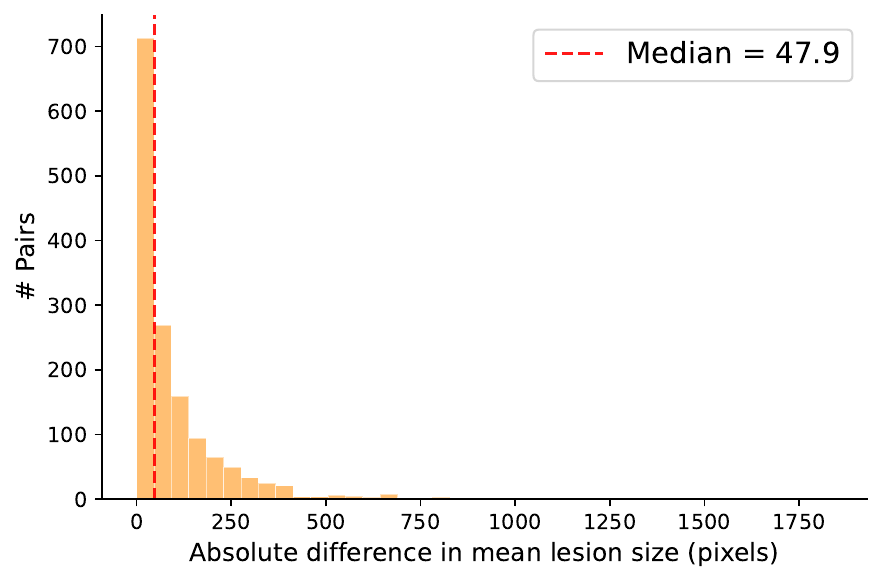}
        \caption{TREND.}
        \label{fig:trend_lesion_dist}
    \end{subfigure}
    \\[1em]
    \begin{subfigure}[t]{0.7\linewidth}
        \includegraphics[width=\linewidth]{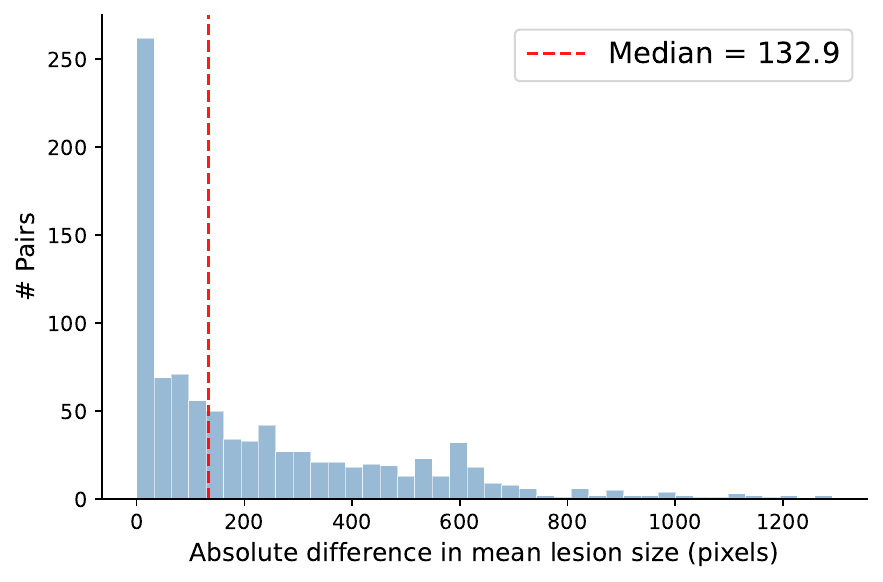}
        \caption{CSC.}
        \label{fig:csc_lesion_dist}
    \end{subfigure}
    \caption{Distribution of paired absolute mean lesion-size differences for TREND~(a) and CSC~(b). 
            For each B-scan pair, the absolute difference between the mean lesion size at visits \(t\) and \(t+1\) is computed in pixels. 
            Larger values indicate stronger inter-visit changes in lesion size, while smaller values indicate more stable lesion size across visits.}
    \label{fig:lesion_dist}
\end{figure}

To better understand the different behavior of \(\mathbf{M}^{\cap}\) and \(\mathbf{M}^{\Delta}\) on TREND and CSC, we analyzed the absolute difference in lesion area between paired B-scans, measured in pixels, as shown in Fig.~\ref{fig:lesion_dist}. CSC showed larger inter-visit differences than TREND, suggesting more frequent changes in lesion extent. This is consistent with the stronger performance of the extent component \(\mathbf{M}^{\Delta}\) on CSC, since this component is designed to capture newly appearing or resolving lesion regions. In contrast, TREND showed smaller paired differences, suggesting more persistent lesion regions across visits, which aligns with the stronger performance of the content component \(\mathbf{M}^{\cap}\).
Finally, combining both local components with the global progression representation~(variant~\circlelabel{5}) yielded the best overall balance across lesion change localization~(on both TREND and CSC) and change classification~(on MARIO).

\begin{table*}[ht]
\centering
\caption{
Ablation study of change components across TREND, CSC, and validation set of MARIO. For TREND and CSC, we report AUPRC/Dice for spatial localization of pair-level change maps~(\(\mathbf{M}^\cup\)). For MARIO, we report change classification metrics with 95\% confidence intervals in parentheses. Best values per metric in \textbf{bold}, second best \underline{underlined}.
(\cmark\ = component enabled; \xmark\ = component disabled.) Dashes~(—) indicate that the explainability evaluation is not applicable when the content and extent maps are not available.}
\label{tab:ablation_change_respresentations}
\resizebox{\textwidth}{!}{%
\begin{tabular}{c ccc ccc ccc ccc}
\toprule
& & & &
\multicolumn{2}{c}{TREND} & &
\multicolumn{2}{c}{CSC} & &
\multicolumn{3}{c}{MARIO~(Validation set)} \\
\cmidrule(lr){5-6} \cmidrule(lr){8-9} \cmidrule(lr){11-13}
& \(\Delta g\) & \(\mathbf{Z}_{\text{content}}\) \(\cap\) & \(\mathbf{Z}_{\text{extent}}\)\(\Delta\) &
AUPRC & Dice & &
AUPRC & Dice & &
F1~(macro) & RK corr. & Specificity \\
\midrule
\circlelabel{1}
& \xmark & \cmark & \cmark
& 0.104 & 0.181 & & 0.235 & 0.327 & &
0.775 {\scriptsize(0.763--0.786)} &
0.688 {\scriptsize(0.672--0.704)} &
\textbf{0.895} {\scriptsize(0.889--0.900)} \\
\circlelabel{2}
& \cmark & \xmark & \xmark
& — & — & & — & — & &
0.798 {\scriptsize(0.786--0.809)} &
0.710 {\scriptsize(0.694--0.726)} &
0.890 {\scriptsize(0.884--0.896)} \\
\circlelabel{3}
& \cmark & \cmark & \xmark
& \underline{0.106} & \underline{0.184} & & 0.140 & 0.231 & &
0.801 {\scriptsize(0.790--0.812)} &
\underline{0.717} {\scriptsize(0.701--0.732)} &
\underline{0.894} {\scriptsize(0.888--0.900)} \\
\circlelabel{4}
& \cmark & \xmark & \cmark
& 0.099 & 0.160 & & \underline{0.255} & \underline{0.363} & &
\textbf{0.804} {\scriptsize(0.793--0.815)} &
\underline{0.717} {\scriptsize(0.700--0.733)} &
\underline{0.894} {\scriptsize(0.888--0.900)} \\
\midrule
\rowcolor{gray!20}
\circlelabel{5}
& \cmark & \cmark & \cmark
& \textbf{0.143} & \textbf{0.232} & & \textbf{0.266} & \textbf{0.375} & &
\underline{0.803} {\scriptsize(0.792--0.814)} &
\textbf{0.718} {\scriptsize(0.702--0.733)} &
0.892 {\scriptsize(0.886--0.898)} \\
\bottomrule
\end{tabular}%
}
\end{table*}

\subsection{Failure Case Analysis}\label{sec:failures}

\begin{figure*}
    \centering
    \includegraphics[width=0.9\linewidth]{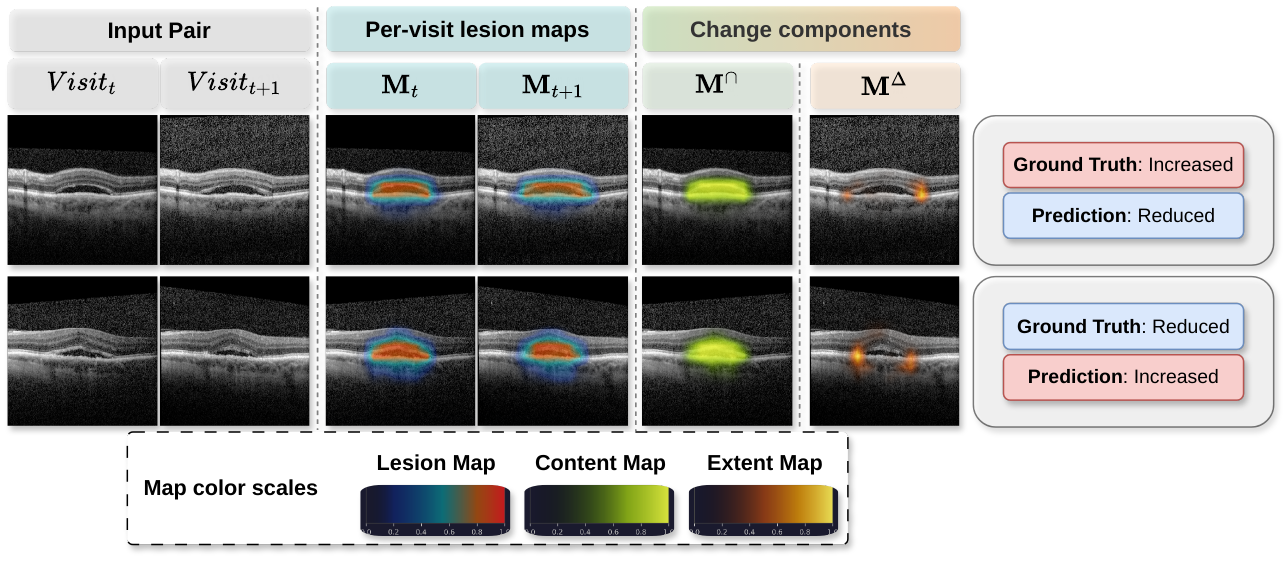}
    \caption{Representative MARIO cases misclassified by LesionTrace. Each row shows one longitudinal pair with the reference and predicted change labels, together with the spatial outputs.}
    \label{fig:failures}
\end{figure*}

To further examine the limitations of LesionTrace, Fig.~\ref{fig:failures} presents representative misclassified cases from the MARIO dataset. In these two examples, SRF is present at both visits, with changes in its extent between the paired B-scans. The localization maps show that LesionTrace identified the spatial extent of the increasing or resolving fluid pocket, but failed to predict the direction of change.
These examples illustrate that identifying pathological regions does not necessarily lead to accurate classification of change direction, particularly when subtle changes occur alongside persistent pathology.

\section{Discussion and Limitations}
LesionTrace demonstrates that lesion-grounded change detection can provide spatially meaningful representations of lesion evolution in longitudinal retinal OCT along with pair-level change classification. 
The qualitative comparisons further highlight the differences between the proposed spatial representations and conventional post-hoc explanations. While Grad-CAM maps were often coarse or predominantly focused on one visit, LesionTrace produced more fine-grained per-visit lesion maps and change maps that showed better agreement with reference lesion annotations. These findings suggest that explicitly incorporating lesion localization into temporal modeling provides a useful spatial basis for characterizing changes across visits, rather than relying exclusively on post-hoc explanations of pair-level predictions.
The quantitative spatial localization results on TREND and CSC further support the transferability of the learned representations beyond the MARIO training population. In particular, evaluation on an independent nAMD cohort and a different retinal disease suggests that the model captured spatial patterns of lesion evolution that are applicable across datasets. From a clinical perspective, such spatial outputs could support longitudinal OCT assessment by highlighting pathological regions that persist, newly appear, or resolve between visits. Although the generalization demonstrated on TREND and CSC concerns spatial localization rather than disease activity classification, the competitive classification performance on MARIO suggests that the learned representations also capture information relevant to distinguishing clinically defined changes in disease activity, beyond the spatial characterization of lesion evolution.

The ablation studies highlight the importance of the proposed supervision signals and their complementary contributions. In particular, pseudo-lesion supervision substantially improved both per-visit lesion localization and pair-level change localization, whereas directional supervision shifts the attention toward change-relevant regions rather than all lesions, improving both change localization and classification performance. 

The contributions of the local change representations also varied across datasets. The stronger performance of the extent component on CSC was consistent with the larger inter-visit lesion-size differences observed in this dataset, as this component is designed to capture newly appearing or resolving lesion regions. In contrast, the relatively stronger performance of the content component on TREND may reflect the greater relevance of overlapping lesion regions when changes in lesion extent are smaller. These observations support the complementary roles of the two local representations in characterizing different patterns of lesion evolution. Furthermore, the global change representation can capture broader structural changes beyond the localized lesion regions, such as retinal layer displacement or elevation associated with fluid accumulation or PED. The ablation results suggest that incorporating this complementary information improves change classification and contributes to more accurate change localization when combined with the local pathways.

Several limitations remain. First, the spatial supervision relies on pseudo-lesion masks generated using PiPViT, which may contain inaccurate or incomplete lesion localization. Such errors could affect the learned spatial representations, particularly for subtle or less frequently represented pathological patterns. Future work could investigate refinement of pseudo-lesion maps to reduce the influence of inaccurate labels.

Second, in routine clinical practice, the activity of nAMD is not assessed exclusively on the basis of a single B-scan. Lesions and fluid accumulations can occur outside the fovea or appear differently between B-scans. Future work should focus on aggregating the findings of individual B-scans to determine the overall activity between the volumes of different time points.  

Third, the failure-case analysis showed that correctly localizing pathological regions does not always lead to accurate classification of disease activity changes, particularly when subtle lesion changes occur alongside largely persistent pathology. Class imbalance and the relative contributions of persistent and changing lesion regions may contribute to these errors. Future work could investigate adaptive weighting of local change components and lesion-level directional supervision to improve sensitivity to subtle changes between visits.

Finally, the evaluation on TREND and CSC demonstrates improved spatial localization performance but does not establish the clinical utility of LesionTrace. In particular, spatial agreement with reference lesion masks does not necessarily indicate that the generated explanations improve clinical decision-making. Future work should therefore consider application-grounded studies involving ophthalmologists to investigate whether the localization maps help clinicians understand model behavior and make more informed clinical decisions. Such evaluations would be important for assessing the clinical applicability of LesionTrace.


\section{Conclusion}\label{sec:conclusion}
This work introduced LesionTrace, a weakly supervised framework for  change detection in longitudinal retinal OCT. By integrating local lesion-level components with a progression-aware global representation, LesionTrace advances retinal OCT change detection by providing both per-visit lesion maps and lesion-change maps within a unified framework.
We evaluated LesionTrace through change classification, spatial localization, and cross-dataset generalization experiments. On MARIO, LesionTrace achieved competitive classification performance compared with black-box state-of-the-art models, while additionally providing spatially explicit change components that can be visualized in the input image space. Spatial localization experiments demonstrated improved per-visit lesion maps and pair-level lesion-change maps, with generalization to an unseen nAMD population, and an unseen retinal disease.
These findings suggest that lesion-grounded temporal modeling
can reveal clinically relevant information missed by current change detection models. Future work should prioritize extension to 3D change detection in retinal OCT, better handling the class imbalance, better understanding of content and extent as change components to  
provide a clinically meaningful basis for longitudinal OCT analysis of retinal disease progression.

\section{Statements of Ethical Approval}
Ethics approval for this post-hoc analysis was obtained from the Ethics Committee of the Medical University of Vienna~(EK: 1246/2016).

\section{CRediT authorship contribution statement}
\textbf{Marzieh Oghbaie:} Conceptualization, Methodology, Software, Formal analysis, Investigation, Validation, Visualization, Writing - original draft, Writing - review \& editing. 
\textbf{Jo\'se Morano:} Conceptualization, Methodology, Formal analysis, Writing - review \& editing. 
\textbf{Taha Emre:} Validation, Writing - review \& editing.
\textbf{Botond Fazekas:} Software, Data curation.
\textbf{G\"unther Weigert, Wolf B\"uhl, Stefan Sacu:} Data curation. 
\textbf{Hrvoje Bogunovi\'c:} Conceptualization, Methodology, Resources, Supervision, Project administration, Funding acquisition, Writing -- review \& editing.

\section{Declaration of competing interest}
The authors declare that they have no known competing financial interests or personal relationships that could have appeared to influence the work reported in this paper.

\section{Acknowledgements}
We thank the Vienna Clinical Study Center Team at
the Department of Ophthalmology, Medical University of
Vienna, for their support. This work was supported in part by the Christian Doppler Research Association, the Austrian Federal Ministry of Economy, Energy and Tourism, the National Foundation for Research, Technology and Development, and Heidelberg Engineering.

\section*{Data Availability}
The MARIO dataset is publicly available through the official repository at \href{https://zenodo.org/records/15270469}{Zenodo}. The AMD-Mix dataset was constructed from publicly available datasets, including \href{http://borealisdata.ca/dataverse/OCTID}{OCTID}, \href{https://data.mendeley.com/datasets/sncdhf53xc/4}{OCTDL}, \href{https://data.mendeley.com/datasets/rscbjbr9sj/2}{Kermany et al.}, \href{https://people.duke.edu/~sf59/RPEDC_Ophth_2013_dataset.htm}{Duke}, and \href{https://hrabbani.site123.me/available-datasets/dataset-for-oct-classification-50-normal-48-amd-50-dme}{NEH}. The private TREND and CSC datasets are not publicly available due to data-sharing restrictions.
\bibliographystyle{elsarticle-num} 
\bibliography{References.bib}

@article{li2020siamese,
  title={Siamese neural networks for continuous disease severity evaluation and change detection in medical imaging},
  author={Li, Matthew D and Chang, Ken and Bearce, Ben and Chang, Connie Y and Huang, Ambrose J and Campbell, J Peter and Brown, James M and Singh, Praveer and Hoebel, Katharina V and Erdo{\u{g}}mu{\c{s}}, Deniz and others},
  journal={NPJ digital medicine},
  volume={3},
  number={1},
  pages={48},
  year={2020},
  publisher={Nature Publishing Group UK London}
}

@article{zeghlache2025deep,
  title={Deep Learning for Retinal Degeneration Assessment: A Comprehensive Analysis of the MARIO AMD Progression Challenge},
  author={Zeghlache, Rachid and Brahim, Ikram and Conze, Pierre-Henri and Lamard, Mathieu and Lazouni, Mohammed El Amine and Elaouaber, Zineb Aziza and Lazouni, Leila Ryma and Nielsen, Christopher and Ahsan, Ahmad O and Wilms, Matthias and others},
  journal={arXiv preprint arXiv:2506.02976},
  year={2025}
}

@article{elsharkawy2021role,
  title={Role of optical coherence tomography imaging in predicting progression of age-related macular disease: A survey},
  author={Elsharkawy, Mohamed and Elrazzaz, Mostafa and Ghazal, Mohammed and Alhalabi, Marah and Soliman, Ahmed and Mahmoud, Ali and El-Daydamony, Eman and Atwan, Ahmed and Thanos, Aristomenis and Sandhu, Harpal Singh and others},
  journal={Diagnostics},
  volume={11},
  number={12},
  pages={2313},
  year={2021},
  publisher={MDPI}
}

@incollection{emre2024automatic,
  title={Automatic detection and prediction of nAMD activity change in retinal OCT using Siamese networks and Wasserstein Distance for ordinality},
  author={Emre, Taha and Ara{\'u}jo, Teresa and Oghbaie, Marzieh and Lachinov, Dmitrii and Aresta, Guilherme and Bogunovi{\'c}, Hrvoje},
  booktitle={International Challenge on Device-Independent Diabetic Macular Edema Onset Prediction},
  pages={106--117},
  year={2024},
  publisher={Springer}
}

@article{freund2015treat,
  title={Treat-and-extend regimens with anti-VEGF agents in retinal diseases: a literature review and consensus recommendations},
  author={Freund, K Bailey and Korobelnik, Jean-Fran{\c{c}}ois and Devenyi, Robert and Framme, Carsten and Galic, John and Herbert, Edward and Hoerauf, Hans and Lanzetta, Paolo and Michels, Stephan and Mitchell, Paul and others},
  journal={Retina},
  volume={35},
  number={8},
  pages={1489--1506},
  year={2015},
  publisher={LWW}
}

@article{kim2023learning,
  title={Learning to compare longitudinal images},
  author={Kim, Heejong and Sabuncu, Mert R},
  journal={arXiv preprint arXiv:2304.02531},
  year={2023}
}

@article{kamraoui2022longitudinal,
  title={Longitudinal detection of new MS lesions using deep learning},
  author={Kamraoui, Reda Abdellah and Mansencal, Boris and Manjon, Jos{\'e} V and Coup{\'e}, Pierrick},
  journal={Frontiers in Neuroimaging},
  volume={1},
  pages={948235},
  year={2022},
  publisher={Frontiers Media SA}
}

@article{kim2025learning,
  title={Learning-based inference of longitudinal image changes: Applications in embryo development, wound healing, and aging brain},
  author={Kim, Heejong and Karaman, Batuhan K and Zhao, Qingyu and Wang, Alan Q and Sabuncu, Mert R and Alzheimer’s Disease Neuroimaging Initiative},
  journal={Proceedings of the National Academy of Sciences},
  volume={122},
  number={8},
  pages={e2411492122},
  year={2025},
  publisher={National Academy of Sciences}
}

@article{li2020automated,
  title={Automated assessment and tracking of COVID-19 pulmonary disease severity on chest radiographs using convolutional siamese neural networks},
  author={Li, Matthew D and Arun, Nishanth T and Gidwani, Mishka and Chang, Ken and Deng, Francis and Little, Brent P and Mendoza, Dexter P and Lang, Min and Lee, Susanna I and O’Shea, Aileen and others},
  journal={Radiology: Artificial Intelligence},
  volume={2},
  number={4},
  pages={e200079},
  year={2020},
  publisher={Radiological Society of North America}
}

@inproceedings{mbakwe2023hierarchical,
  title={Hierarchical vision transformers for disease progression detection in chest X-ray images},
  author={Mbakwe, Amarachi B and Wang, Lyuyang and Moradi, Mehdi and Lourentzou, Ismini},
  booktitle={International Conference on Medical Image Computing and Computer-Assisted Intervention},
  pages={685--695},
  year={2023},
  organization={Springer}
}

@inproceedings{karwande2022chexrelnet,
  title={Chexrelnet: An anatomy-aware model for tracking longitudinal relationships between chest x-rays},
  author={Karwande, Gaurang and Mbakwe, Amarachi B and Wu, Joy T and Celi, Leo A and Moradi, Mehdi and Lourentzou, Ismini},
  booktitle={International Conference on Medical Image Computing and Computer-Assisted Intervention},
  pages={581--591},
  year={2022},
  organization={Springer}
}

@inproceedings{dehaghanirepresentation,
  title={Representation learning with a transformer-based detection model for localized chest x-ray disease and progression detection},
  author={Eshraghi Dehaghani, Mehrdad and Sabour, Amirhossein and Madu, Amarachi B and Lourentzou, Ismini and Moradi, Mehdi},
  booktitle={International Conference on Medical Image Computing and Computer-Assisted Intervention},
  pages={578--587},
  year={2024},
  organization={Springer}
}

@incollection{hao2024deep,
  title={Deep Learning Approaches for Monitoring Age-Related Macular Degeneration Progression in Optical Coherence Tomography},
  author={Hao, Yiding},
  booktitle={International Challenge on Device-Independent Diabetic Macular Edema Onset Prediction},
  pages={77--86},
  year={2024},
  publisher={Springer}
}

@incollection{zhang2024patch,
  title={Patch Progression Masked Autoencoder with Fusion CNN Network for Classifying Evolution Between Two Pairs of 2D OCT Slices},
  author={Zhang, Philippe and Jiang, Weili and Li, Yihao and Zhang, Jing and Matta, Sarah and Tan, Yubo and Lin, Hui and Wang, Haoshen and Pan, Jiangtian and Xu, Hui and others},
  booktitle={International Challenge on Device-Independent Diabetic Macular Edema Onset Prediction},
  pages={97--105},
  year={2024},
  publisher={Springer}
}

@incollection{bekkers2024exploring,
  title={Exploring the Use of Off-the-Shelf AI Models for Complex Medical Tasks: ResNet18 for Predicting Age-Related Macular Degeneration},
  author={Bekkers, Amerens A and van Liebergen, Nina M and Kuijf, Hugo J},
  booktitle={International Challenge on Device-Independent Diabetic Macular Edema Onset Prediction},
  pages={118--125},
  year={2024},
  publisher={Springer}
}

@incollection{ding2024ai,
  title={AI-Driven Analysis of Sequential OCT Images for Detecting Neovascular Activity in Age-Related Macular Degeneration to Optimize Anti-VEGF Therapy},
  author={Ding, Yi},
  booktitle={International Challenge on Device-Independent Diabetic Macular Edema Onset Prediction},
  pages={126--134},
  year={2024},
  publisher={Springer}
}

@incollection{huber2024monitoring,
  title={Monitoring Age-Related Macular Degeneration Progression in Optical Coherence Tomography (MARIO), Task 1-MICCAI Challenge 2024, jkulinzstudents Submission},
  author={Huber, Marcel and Binder, Patrick and Frohmann, Markus},
  booktitle={International Challenge on Device-Independent Diabetic Macular Edema Onset Prediction},
  pages={154--162},
  year={2024},
  publisher={Springer}
}

@incollection{budimir2024modular,
  title={Modular Transformer-Based Monitoring and Prediction of Wet AMD Progression Using OCT Imaging},
  author={Budimir, Lovre Antonio and Matovinovi{\'c}, Ivana and Vr{\v{s}}nak, Donik and Lon{\v{c}}ari{\'c}, Sven},
  booktitle={International Challenge on Device-Independent Diabetic Macular Edema Onset Prediction},
  pages={172--181},
  year={2024},
  publisher={Springer}
}

@incollection{beltran2024classification,
  title={Classification and Prediction of Age-Related Macular Degeneration Progression Using OCT Images and Multiple Instance Learning},
  author={Beltr{\'a}n-Carrero, Alberto J and Torresano-Rodr{\'\i}guez, Javier and Santos-Vicente, Esther and Hern{\'a}ndez-Lastras, Mar{\'\i}a J Aparicio and Caballero-Sastre, {\'A}lvaro and Ledesma-Carbayo, Mar{\'\i}a J and G{\'o}mez-Valverde, Juan J},
  booktitle={International Challenge on Device-Independent Diabetic Macular Edema Onset Prediction},
  pages={201--210},
  year={2024},
  publisher={Springer}
}

@article{zhou2023foundation,
  title={A foundation model for generalizable disease detection from retinal images},
  author={Zhou, Yukun and Chia, Mark A and Wagner, Siegfried K and Ayhan, Murat S and Williamson, Dominic J and Struyven, Robbert R and Liu, Timing and Xu, Moucheng and Lozano, Mateo G and Woodward-Court, Peter and others},
  journal={Nature},
  volume={622},
  number={7981},
  pages={156--163},
  year={2023},
  publisher={Nature Publishing Group UK London}
}

@inproceedings{liu2021swin,
  title={Swin transformer: Hierarchical vision transformer using shifted windows},
  author={Liu, Ze and Lin, Yutong and Cao, Yue and Hu, Han and Wei, Yixuan and Zhang, Zheng and Lin, Stephen and Guo, Baining},
  booktitle={Proceedings of the IEEE/CVF international conference on computer vision},
  pages={10012--10022},
  year={2021}
}

@article{prabhushankar2022olives,
  title={Olives dataset: Ophthalmic labels for investigating visual eye semantics},
  author={Prabhushankar, Mohit and Kokilepersaud, Kiran and Logan, Yash-yee and Trejo Corona, Stephanie and AlRegib, Ghassan and Wykoff, Charles},
  journal={Advances in Neural Information Processing Systems},
  volume={35},
  pages={9201--9216},
  year={2022}
}

@inproceedings{hadsell2006dimensionality,
  title={Dimensionality reduction by learning an invariant mapping},
  author={Hadsell, Raia and Chopra, Sumit and LeCun, Yann},
  booktitle={2006 IEEE computer society conference on computer vision and pattern recognition (CVPR'06)},
  volume={2},
  pages={1735--1742},
  year={2006},
  organization={IEEE}
}

@article{bromley1993signature,
  title={Signature verification using a" siamese" time delay neural network},
  author={Bromley, Jane and Guyon, Isabelle and LeCun, Yann and S{\"a}ckinger, Eduard and Shah, Roopak},
  journal={Advances in neural information processing systems},
  volume={6},
  year={1993}
}

@article{gholami2020octid,
  title={OCTID: Optical coherence tomography image database},
  author={Gholami, Peyman and Roy, Priyanka and Parthasarathy, Mohana Kuppuswamy and Lakshminarayanan, Vasudevan},
  journal={Computers \& Electrical Engineering},
  volume={81},
  pages={106532},
  year={2020},
  publisher={Elsevier}
}

@article{kulyabin2024octdl,
  title={Octdl: Optical coherence tomography dataset for image-based deep learning methods},
  author={Kulyabin, Mikhail and Zhdanov, Aleksei and Nikiforova, Anastasia and Stepichev, Andrey and Kuznetsova, Anna and Ronkin, Mikhail and Borisov, Vasilii and Bogachev, Alexander and Korotkich, Sergey and Constable, Paul A and others},
  journal={Scientific Data},
  volume={11},
  number={1},
  pages={365},
  year={2024},
  publisher={Nature Publishing Group UK London}
}

@article{kermany2018identifying,
  title={Identifying medical diagnoses and treatable diseases by image-based deep learning},
  author={Kermany, Daniel S and Goldbaum, Michael and Cai, Wenjia and Valentim, Carolina CS and Liang, Huiying and Baxter, Sally L and McKeown, Alex and Yang, Ge and Wu, Xiaokang and Yan, Fangbing and others},
  journal={cell},
  volume={172},
  number={5},
  pages={1122--1131},
  year={2018},
  publisher={Elsevier}
}

@article{vaswani2017attention,
  title={Attention is all you need},
  author={Vaswani, Ashish and Shazeer, Noam and Parmar, Niki and Uszkoreit, Jakob and Jones, Llion and Gomez, Aidan N and Kaiser, {\L}ukasz and Polosukhin, Illia},
  journal={Advances in neural information processing systems},
  volume={30},
  year={2017}
}

@inproceedings{woo2023convnext,
  title={Convnext v2: Co-designing and scaling convnets with masked autoencoders},
  author={Woo, Sanghyun and Debnath, Shoubhik and Hu, Ronghang and Chen, Xinlei and Liu, Zhuang and Kweon, In So and Xie, Saining},
  booktitle={Proceedings of the IEEE/CVF conference on computer vision and pattern recognition},
  pages={16133--16142},
  year={2023}
}

@inproceedings{fecso2025retfiner,
  title={RetFiner: A Vision-Language Refinement Scheme for Retinal Foundation Models},
  author={Fecso, Ronald and Morano, Jos{\'e} and Schmidt-Erfurth, Ursula and Bogunovi{\'c}, Hrvoje},
  booktitle={International Conference on Medical Image Computing and Computer-Assisted Intervention},
  pages={541--551},
  year={2025},
  organization={Springer}
}

@article{oghbaie2025pipvit,
  title={PiPViT: Patch-based Visual Interpretable Prototypes for Retinal Image Analysis},
  author={Oghbaie, Marzieh and Ara{\'u}joa, Teresa and Bogunovi{\'c}, Hrvoje},
  journal={arXiv preprint arXiv:2506.10669},
  year={2025}
}

@inproceedings{daudt2018fully,
  title={Fully convolutional siamese networks for change detection},
  author={Daudt, Rodrigo Caye and Le Saux, Bertr and Boulch, Alexandre},
  booktitle={2018 25th IEEE international conference on image processing (ICIP)},
  pages={4063--4067},
  year={2018},
  organization={IEEE}
}

@Article{rs15071860,
AUTHOR = {Aleissaee, Abdulaziz Amer and Kumar, Amandeep and Anwer, Rao Muhammad and Khan, Salman and Cholakkal, Hisham and Xia, Gui-Song and Khan, Fahad Shahbaz},
TITLE = {Transformers in Remote Sensing: A Survey},
JOURNAL = {Remote Sensing},
VOLUME = {15},
YEAR = {2023},
NUMBER = {7},
ARTICLE-NUMBER = {1860},
URL = {https://www.mdpi.com/2072-4292/15/7/1860},
ISSN = {2072-4292},
DOI = {10.3390/rs15071860}
}

@article{KATTENBORN202124,
title = {Review on Convolutional Neural Networks (CNN) in vegetation remote sensing},
journal = {ISPRS Journal of Photogrammetry and Remote Sensing},
volume = {173},
pages = {24-49},
year = {2021},
issn = {0924-2716},
doi = {https://doi.org/10.1016/j.isprsjprs.2020.12.010},
url = {https://www.sciencedirect.com/science/article/pii/S0924271620303488},
author = {Teja Kattenborn and Jens Leitloff and Felix Schiefer and Stefan Hinz},
}

@ARTICLE{11186218,
  author={Fazekas, Botond and Aresta, Guilherme and Seeböck, Philipp and Mai, Julia and Schmidt-Erfurth, Ursula and Bogunović, Hrvoje},
  journal={IEEE Transactions on Medical Imaging}, 
  title={SD-RetinaNet: Topologically Constrained Semi-Supervised Retinal Lesion and Layer Segmentation in OCT}, 
  year={2026},
  volume={45},
  number={3},
  pages={945-959},
  doi={10.1109/TMI.2025.3615240}}

@article{nkrumah2020biomarkers,
  title={Biomarkers for central serous chorioretinopathy},
  author={Nkrumah, Gideon and Paez-Escamilla, Manuel and Singh, Sumit Randhir and Rasheed, Mohammed Abdul and Maltsev, Dmitri and Guduru, Abhilash and Chhablani, Jay},
  journal={Therapeutic advances in ophthalmology},
  volume={12},
  pages={2515841420950846},
  year={2020},
  publisher={SAGE Publications Sage UK: London, England}
}

@article{silva2018treat,
  title={Treat-and-extend versus monthly regimen in neovascular age-related macular degeneration: results with ranibizumab from the TREND study},
  author={Silva, Rufino and Berta, Andr{\'a}s and Larsen, Michael and Macfadden, Wayne and Feller, Chrystel and Mon{\'e}s, Jordi and TREND Study Group and others},
  journal={Ophthalmology},
  volume={125},
  number={1},
  pages={57--65},
  year={2018},
  publisher={Elsevier}
}

@ARTICLE{noor,
  author={Rasti, Reza and Rabbani, Hossein and Mehridehnavi, Alireza and Hajizadeh, Fedra},
  journal={IEEE Transactions on Medical Imaging}, 
  title={Macular OCT Classification Using a Multi-Scale Convolutional Neural Network Ensemble}, 
  year={2018},
  volume={37},
  number={4},
  pages={1024-1034},
  doi={10.1109/TMI.2017.2780115}}

@article{duke,
  title={Quantitative classification of eyes with and without intermediate age-related macular degeneration using optical coherence tomography},
  author={Farsiu, Sina and Chiu, Stephanie J and O'Connell, Rachelle V and Folgar, Francisco A and Yuan, Eric and Izatt, Joseph A and Toth, Cynthia A and Age-Related Eye Disease Study 2 Ancillary Spectral Domain Optical Coherence Tomography Study Group and others},
  journal={Ophthalmology},
  volume={121},
  number={1},
  pages={162--172},
  year={2014},
  publisher={Elsevier}
}

@article{gerendas2018correlation,
  title={Correlation between morphological characteristics in spectral-domain-optical coherence tomography, different functional tests and a patient's subjective handicap in acute central serous chorioretinopathy},
  author={Gerendas, Bianca S and Kroisamer, Julia-Sophie and Buehl, Wolf and Rezar-Dreindl, Sandra M and Eibenberger, Katharina M and Pablik, Eleonore and Schmidt-Erfurth, Ursula and Sacu, Stefan},
  journal={Acta ophthalmologica},
  volume={96},
  number={7},
  pages={e776--e782},
  year={2018},
  publisher={Wiley Online Library}
}

@article{selvaraju2020grad,
  title={Grad-CAM: visual explanations from deep networks via gradient-based localization},
  author={Selvaraju, Ramprasaath R and Cogswell, Michael and Das, Abhishek and Vedantam, Ramakrishna and Parikh, Devi and Batra, Dhruv},
  journal={International journal of computer vision},
  volume={128},
  number={2},
  pages={336--359},
  year={2020},
  publisher={Springer}
}

@article{dosovitskiy2020image,
  title={An image is worth 16x16 words: Transformers for image recognition at scale},
  author={Dosovitskiy, Alexey and Beyer, Lucas and Kolesnikov, Alexander and Weissenborn, Dirk and Zhai, Xiaohua and Unterthiner, Thomas and Dehghani, Mostafa and Minderer, Matthias and Heigold, Georg and Gelly, Sylvain and others},
  journal={arXiv preprint arXiv:2010.11929},
  year={2020}
}

@inproceedings{karpathy2014large,
  title={Large-scale video classification with convolutional neural networks},
  author={Karpathy, Andrej and Toderici, George and Shetty, Sanketh and Leung, Thomas and Sukthankar, Rahul and Fei-Fei, Li},
  booktitle={Proceedings of the IEEE conference on Computer Vision and Pattern Recognition},
  pages={1725--1732},
  year={2014}
}

@inproceedings{lin2017focal,
  title={Focal loss for dense object detection},
  author={Lin, Tsung-Yi and Goyal, Priya and Girshick, Ross and He, Kaiming and Doll{\'a}r, Piotr},
  booktitle={Proceedings of the IEEE international conference on computer vision},
  pages={2980--2988},
  year={2017}
}

@inproceedings{carion2020end,
  title={End-to-end object detection with transformers},
  author={Carion, Nicolas and Massa, Francisco and Synnaeve, Gabriel and Usunier, Nicolas and Kirillov, Alexander and Zagoruyko, Sergey},
  booktitle={European conference on computer vision},
  pages={213--229},
  year={2020},
  organization={Springer}
}

@article{cho2010optical,
  title={Optical coherence tomography features of acute central serous chorioretinopathy versus neovascular age-related macular degeneration},
  author={Cho, Minhee and Athanikar, Aditya and Paccione, Jeffrey and Wald, Kenneth J},
  journal={British journal of ophthalmology},
  volume={94},
  number={5},
  pages={597--599},
  year={2010},
  publisher={BMJ Publishing Group Ltd}
}

@article{paszke2019pytorch,
  title={Pytorch: An imperative style, high-performance deep learning library},
  author={Paszke, Adam and Gross, Sam and Massa, Francisco and Lerer, Adam and Bradbury, James and Chanan, Gregory and Killeen, Trevor and Lin, Zeming and Gimelshein, Natalia and Antiga, Luca and others},
  journal={Advances in neural information processing systems},
  volume={32},
  year={2019}
}

@INPROCEEDINGS{5206848,
  author={Deng, Jia and Dong, Wei and Socher, Richard and Li, Li-Jia and Kai Li and Li Fei-Fei},
  booktitle={2009 IEEE Conference on Computer Vision and Pattern Recognition}, 
  title={ImageNet: A large-scale hierarchical image database}, 
  year={2009},
  volume={},
  number={},
  pages={248-255},
  doi={10.1109/CVPR.2009.5206848}}

@article{schmidt2017view,
  title={A view of the current and future role of optical coherence tomography in the management of age-related macular degeneration},
  author={Schmidt-Erfurth, U and Klimscha, S and Waldstein, SM and Bogunovi{\'c}, H},
  journal={Eye},
  volume={31},
  number={1},
  pages={26--44},
  year={2017},
  publisher={Nature Publishing Group}
}

@article{teo2020detrimental,
  title={Detrimental effect of delayed re-treatment of active disease on outcomes in neovascular age-related macular degeneration: the RAMPS study},
  author={Teo, Kelvin Yi Chong and Saxena, Nakul and Gan, Alfred and Wong, Tien Y and Gillies, Mark C and Chakravarthy, Usha and Cheung, Chui Ming Gemmy},
  journal={Ophthalmology Retina},
  volume={4},
  number={9},
  pages={871--880},
  year={2020},
  publisher={Elsevier}
}

\end{document}